\documentclass[10pt,twocolumn,letterpaper]{article}

\usepackage[pagenumbers]{cvpr}      %

\usepackage{makecell}
\usepackage{graphicx}
\usepackage{booktabs}
\usepackage{float}
\usepackage{multirow}
\usepackage{mathtools}
\usepackage{wrapfig}
\usepackage{comment}
\usepackage{tabularx}
\usepackage[normalem]{ulem}
\usepackage{xcolor}
\usepackage{algorithm}
\usepackage{algpseudocode}
\usepackage{stfloats}
\usepackage{placeins}

\definecolor{zuhaocolor}{RGB}{255,165,0}

\definecolor{cvprblue}{rgb}{0.21,0.49,0.74}
\usepackage{xr}
\usepackage[pagebackref,breaklinks,colorlinks,allcolors=cvprblue]{hyperref}

\def\confName{CVPR}
\def\confYear{2027}

\newcommand{\method}{DexNDF\xspace}
\newcommand{\handmodel}{TorusHand\xspace}

\title{\method: Object-Aware Geometric Dexterous Hand Priors}

\author{
Zuhao Liu \qquad Tolga Birdal\\
Imperial College London
}

\usepackage{amsmath,amssymb,amsfonts,amsthm,bm,mathtools,xspace}

\newtheorem{proposition}{Proposition}

\newtheorem{definition}{Definition}
\newtheorem{remark}{Remark}

\newcommand{\R}{\mathbb{R}}
\newcommand{\Rp}{\mathbb{R}_{\geq 0}}

\newcommand{\E}{\mathbb{E}}

\newcommand{\Man}{\mathcal{M}}
\newcommand{\Mane}{\mathcal{M}_{e}}
\newcommand{\Sp}{\mathbb{S}}
\newcommand{\SO}{\mathrm{SO}}
\newcommand{\SE}{\mathrm{SE}}

\newcommand{\Tang}{\mathcal{T}}
\newcommand{\ZeroSet}{\mathcal{S}}
\newcommand{\EmbodSet}{\mathcal{E}}

\newcommand{\metric}{\mathfrak{g}}
\newcommand{\Exp}{\mathrm{Exp}}
\newcommand{\Log}{\mathrm{Log}}
\newcommand{\rgrad}{\mathrm{grad}}
\newcommand{\egrad}{\nabla}
\newcommand{\Proj}{\boldsymbol{\Pi}}
\newcommand{\distM}{d_{\Man}}
\newcommand{\distMp}{d_{\Man,p}}
\newcommand{\distMe}{d_{\Mane}}

\newcommand{\dvol}{\mathrm{d}\mathrm{vol}_{\Man}}

\newcommand{\x}{\mathbf{x}}
\newcommand{\xj}{\mathbf{x}_{j}}
\newcommand{\xprime}{\mathbf{x}'}
\newcommand{\xjprime}{\mathbf{x}'_{j}}
\newcommand{\xstar}{\mathbf{x}^{\star}}

\newcommand{\xneg}{\mathbf{x}^{-}}
\newcommand{\xt}{\mathbf{x}_{t}}

\newcommand{\thetab}{\boldsymbol{\theta}}

\newcommand{\q}{\mathbf{q}}
\newcommand{\vvec}{\mathbf{v}}
\newcommand{\vj}{\mathbf{v}_{j}}
\newcommand{\uvec}{\mathbf{u}}
\newcommand{\uj}{\mathbf{u}_{j}}
\newcommand{\tvec}{\bm{\xi}}
\newcommand{\kvec}{\mathbf{k}}

\newcommand{\gvec}{\mathbf{g}}
\newcommand{\gj}{\mathbf{g}_{j}}
\newcommand{\xib}{\boldsymbol{\xi}}

\newcommand{\Imat}{\mathbf{I}}
\newcommand{\Jmat}{\mathbf{J}}
\newcommand{\Rot}{\mathbf{R}}
\newcommand{\Wmat}{\mathbf{W}}

\newcommand{\Obj}{\mathcal{O}}
\newcommand{\Objp}{\mathcal{O}'}
\newcommand{\zO}{\mathbf{z}_{\Obj}}
\newcommand{\zOp}{\mathbf{z}_{\Objp}}
\newcommand{\dobj}{d_{\mathrm{obj}}}
\newcommand{\GraspSet}{\mathcal{G}}
\newcommand{\Neigh}{\mathcal{N}}
\newcommand{\Pool}{\mathcal{P}}
\newcommand{\dnn}{\texorpdfstring{d_{\mathrm{NN}}}{dNN}}
\newcommand{\ogdnn}{\texorpdfstring{{d_{\mathrm{NN}}^{\mathrm{Obj}}}}{OG-dNN}}
\newcommand{\Params}{\Phi}
\newcommand{\fndf}{f_{\Params}}
\newcommand{\Energy}{E_{\Params}}
\newcommand{\PartFn}{Z}
\newcommand{\Adap}{A_{e}}
\newcommand{\Pred}{g_{\psi}}
\newcommand{\hfeat}{\mathbf{h}}
\newcommand{\htilde}{\tilde{\mathbf{h}}}
\newcommand{\hbarfeat}{\bar{\mathbf{h}}}

\newcommand{\AUC}{\mathrm{AUC}}
\newcommand{\MPJPE}{\mathrm{MPJPE}}
\newcommand{\FID}{\mathrm{FID}}
\newcommand{\APD}{\mathrm{APD}}

\newcommand{\Loss}{\mathcal{L}}
\newcommand{\LossDist}{\mathcal{L}_{\mathrm{dist}}}
\newcommand{\LossDir}{\mathcal{L}_{\mathrm{dir}}}
\newcommand{\LossAlign}{\mathcal{L}_{\mathrm{align}}}
\newcommand{\rew}{r}
\newcommand{\gate}{g}

\DeclarePairedDelimiter{\norm}{\lVert}{\rVert}
\DeclarePairedDelimiter{\abs}{\lvert}{\rvert}
\DeclarePairedDelimiter{\ip}{\langle}{\rangle}
\DeclareMathOperator*{\argmin}{arg\,min}

\DeclareMathOperator{\clip}{clip}

\renewcommand{\paragraph}[1]{{\vspace{0.3mm}\noindent \bf #1}.}

\begin{document}

\twocolumn[{%
  \renewcommand\twocolumn[1][]{#1}%
  \maketitle
  \begin{center}
  \vspace{-7.5mm}
    \includegraphics[width=\textwidth]{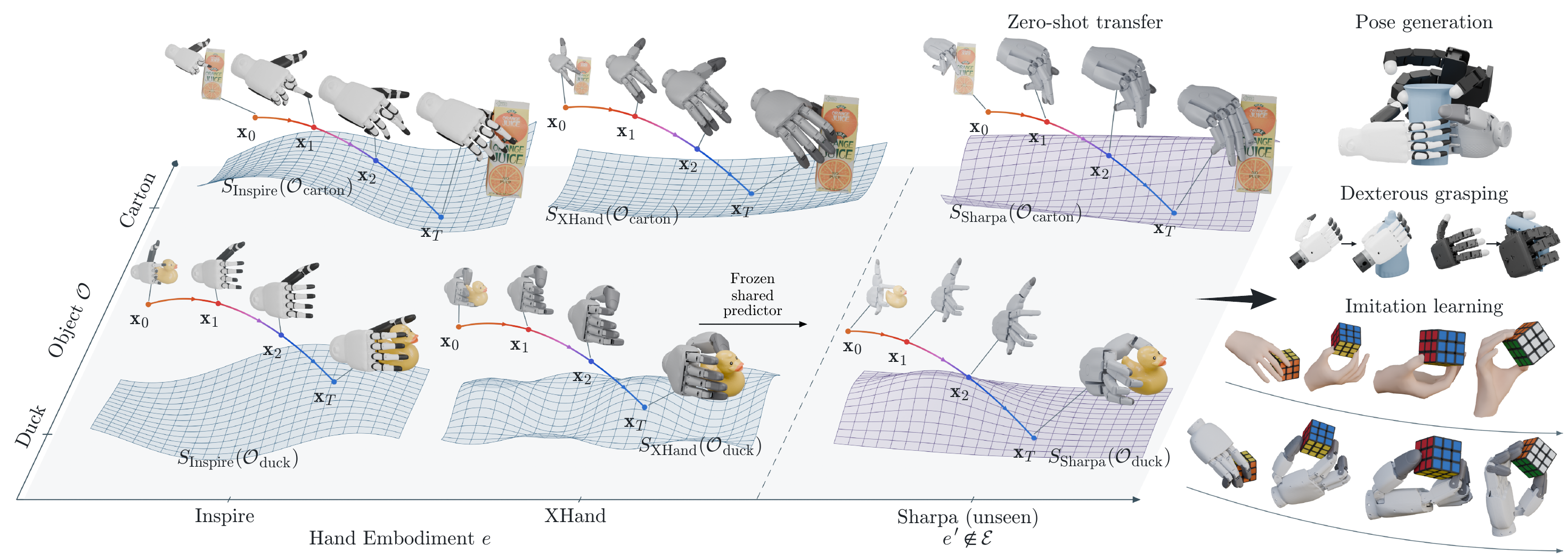}
    \vspace{-6mm}
    \captionof{figure}{
      \textbf{\method overview}. \textbf{(left)} Our object and embodiment conditional model is a principled method to learn data-driven priors as subspace of high-dimensional Riemannian manifolds, representing plausible dexterous robot hands in a geometric neural distance field. \textbf{(right)} \method provides a natural guidance for a range of downstream applications including pose generation, dexterous grasping, and imitation learning via RL or MPC. \textbf{(middle)} The cross-embodiment field also supports zero-shot transfer to unseen robot hands.
    }
    \label{fig:teaser}
  \end{center}
  \vspace{-1mm}
}]

\begin{abstract}

Learning dexterous manipulation priors requires modeling object-dependent robot-hand configuration spaces from sparse demonstrations. We introduce \method{}, a cross-embodiment, object-aware geometric neural distance field. We represent revolute joints on a product of circles via our \handmodel{}. Through embodiment-specific embeddings, object-aware grasp pooling, and negative sampling, we learn a shared conditional field, which is formulated as an energy-based model, that connects distance-field gradients to the Riemannian score, yielding a \emph{score direction supervision} alongside distance regression. Our novel \emph{stochastic tempered geodesic projection} unifies denoising and sampling. To zero-shot generalize to unseen hands, we train only a lightweight adapter using kinematic correspondences, requiring no target-hand interaction data. Over six training embodiments and one unseen hand, we demonstrate improved denoising and manipulation performance across pose denoising, pose generation, dexterous grasping, RL-based imitation learning, and model predictive control.
\end{abstract}
    
\vspace{-3mm}
\section{Introduction}
\label{sec:intro}
\vspace{-1mm}
Dexterous manipulation requires robots to find plausible hand configurations to interact with objects, underpinning grasp synthesis, motion retargeting, imitation learning, and model predictive control~\cite{li2025maniptrans,yang2026omniretarget,williams2016aggressive,pan2025spider}. Yet, robot hands differ substantially in skeletal topology, joint limits, and degrees of freedom. Changing the hand changes the configuration space itself, while changing the object changes which configurations are plausible within that space. A reusable \emph{manipulation prior} must capture both dependencies, support accurate pose correction and diverse generation, and ideally transfer to hands unseen during training.

Recent works advance dexterous grasp generation~\cite{wei2025mathcal,wu2026cedex} and learning from human demonstrations~\cite{li2025maniptrans,pan2025spider}, but target particular applications rather than a shared, queryable model of plausibility. Human pose priors support correction and generation through neural distance fields~\cite{he2024nrdf,tiwari2022pose}, diffusion~\cite{ci2023gfpose}, and flow matching~\cite{nadar2026posedflow}. HaNDF~\cite{liu2026handf} further conditions human hand articulations on object geometry. However, these priors assume prescribed skeletal structures and do not directly accommodate robotic hands with different configuration spaces. Moreover, sparse per-object robot demonstrations leave plausible configurations unobserved, compromising nearest-neighbor distance supervision. %

We introduce \textbf{\method{}} (\cref{fig:teaser}), a cross-embodiment, object-aware, energy-based geometric neural distance field for dexterous robot hands. We begin by introducing \textbf{\handmodel}, a representation of internal hand articulation, excluding the wrist, on the product torus $(S^1)^J$, where each circle represents one revolute joint. We then use embodiment-specific adapters to map configurations into a shared latent space. Given a latent code and an object-condition, \method{} is trained to estimate the distance to plausible articulations. To address sparse supervision, we pool reference grasps from geometrically similar objects and construct negative candidates using configurations from outside this neighborhood.
We additionally ensure latent feature alignment across embodiments. 
We formulate \method{} as an \emph{energy-based model} making a formal link between distance-field gradients and the Riemannian score, motivating a score direction matching loss that supervises pose-correction directions alongside scalar distances. For inference, we introduce a \emph{stochastic tempered geodesic projection} providing explicit control over exploration and concentration around plausible modes. To obtain the \method{} for an unseen hand, we train a lightweight adapter using kinematic correspondences while keeping the shared field frozen, enabling zero-shot transfer with respect to target-hand interaction demonstrations.
\textbf{Our contributions are}:
\begin{itemize}[topsep=0.1em,itemsep=0.1em]
    \item \textbf{\method{}}, an object-aware dexterous manipulation prior realized as a geometric neural distance field, 
    \item \textbf{\handmodel}, a minimal geometric parameterization of hands on the product torus,
    \item \textbf{Novel training losses}, combining score direction supervision with object-aware sampling to learn from sparse robot interactions,
    \item \textbf{ATGP}, a novel adaptive tempered geodesic projection algorithm for controlled optimization and generation from \method{} prior.
\end{itemize}
We deploy \method{} across five settings: object/hand-conditioned hand denoising/pose generation, dexterous grasping, RL-based imitation, and model predictive control. Across six different embodiments, \method{} demonstrates consistent gains.
Experiments on an unseen hand further show transfer without target-hand interaction demonstrations. Our poject page is available at \url{https://circle-group.github.io/research/DexNDF/}.

\vspace{-1mm}
\section{Related Work}
\label{sec:related_work}
\vspace{-1mm}
\paragraph{Human and hand priors}
Learned priors regularize ill-posed optimization and guide motion generation across human bodies and hands via VAEs and conditional autoencoders~\cite{rempe2021humor,duran2024hmp,berndt2026pihand}, adversarial discriminators~\cite{peng2021amp}, diffusion models~\cite{ye2024g,weng2024dexdiffuser}, and neural distance fields (NDFs)~\cite{chibane2020ndf,gropp2020implicit,tiwari2022pose,he2024nrdf,yu2026nrmf,yu2026nrmf,liu2026handf,gu2026pdfhr}. While Riemannian generative models~\cite{debortoli2022riemannian,huang2022riemannian,jing2022torsional} and Riemannian NDFs on $\Sp^3$ or $\SE(3)$~\cite{he2024nrdf,liu2026handf} respect rotational geometry, existing robot priors remain scarce due to limited per-object robot data, complex object conditioning, and the prohibitive cost of iterative diffusion or score distillation~\cite{poole2023dreamfusion,ye2024g} across massively parallel RL environments. We address these limitations with \method{}, a cross-embodiment Riemannian neural distance field on the minimal joint torus $(\Sp^1)^J$ that supports fast, closed-form gradient projection and plausibility scoring at scale.

\paragraph{Dexterous imitation learning}
Learning from demonstrations reduces unguided exploration in high-dimensional control across humanoid locomotion~\cite{peng2018deepmimic,peng2021amp,tessler2024maskedmimic,mu2026smp,yang2026omniretarget,gu2026pdfhr,shi2026egohumanoid}, animal-inspired skills~\cite{peng2020learning}, and dexterous manipulation~\cite{qin2022dexmv,christen2022dgrasp,xu2023unidexgrasp,wan2023unidexgrasp2,zhang2024graspxl,li2025maniptrans,sharma2026one,sadjadpour2026morphometric,pan2025spider,lum2025crossing}. Reference trajectories typically guide reinforcement learning~\cite{sutton1998reinforcement,peng2018deepmimic,li2025maniptrans} or sampling-based trajectory optimization~\cite{williams2016aggressive,pan2025spider} without costly teleoperation. However, extracting demonstrations from video requires multi-stage 3D hand--object reconstruction~\cite{chen2022alignsdf,liu2025easyhoi,wang2025magichoi,li20264d} and kinematic retargeting~\cite{yang2026omniretarget,wu2026toporetarget,li2025maniptrans,pan2025spider}, often under egocentric camera motion~\cite{liu2022hoi4d,yu2025dyn,zeng2026stablehand}. Compounding errors across these stages degrade reference fidelity and downstream policy learning.

\paragraph{Motion retargeting and cross-embodiment transfer}
Transferring human motions to dexterous robot hands is challenged by substantial discrepancies in morphology, joint topology, and actuation~\cite{sadjadpour2026morphometric,li2025maniptrans,sharma2026one,pan2025spider,mandi2025dexmachina,wu2026toporetarget,feng2026minimalist}. Existing approaches rely on predefined joint-to-link mappings~\cite{li2025maniptrans}, morphometric MANO deformations~\cite{sadjadpour2026morphometric}, topological interaction graphs~\cite{wu2026toporetarget}, or contact-centric representations for cross-embodiment grasp synthesis~\cite{li2023gendexgrasp,wei2025mathcal,wu2026cedex}. However, purely kinematic or contact-matching retargeting cannot eliminate morphological mismatches or guarantee physically feasible robot configurations.

\section{\method{}: Geometric Dexterous Hand NDF}
\label{sec:method}

We learn a unified, object-aware prior over physically plausible robot hand configurations across embodiments that both scores realism in a single forward pass and projects corrupted states onto the space of valid interactions. After presenting our minimal articulation model (\cref{subsec:riemannian_hand_model}), we cast \method{} as an energy-based distance field enabling geodesic projection and sampling (\cref{subsec:ndf_ebm}). \cref{subsec:training} introduces our training objectives and followed by integration into downstream tasks (\cref{sec:downstream_integration}).

\vspace{-0.5mm}
\subsection{A minimal robot hand parameterization}
\label{subsec:riemannian_hand_model}
\vspace{-0.5mm}
Prior pose distance fields~\cite{he2024nrdf,yu2026nrmf,liu2026handf} were designed for the human skeleton (SMPL/MANO~\cite{loper2023smpl,romero2022embodied}), where each joint is modeled as a 3-DoF articulation in $\SO(3)$. Yet, dexterous robot hands~\cite{inspire2026dexterous,wonik2026allegro,robotera2026xhand,shadow2026dexterous,sharpa_wave} 
realize biological joints %
as serial chains of 1-DoF revolute (hinge) actuators.

Consider a robotic hand embodiment $e \in \EmbodSet$ comprising $J_e$ revolute joints (we drop the subscript $e$ when clear from context). Each joint $j \!\in\! \{1, \!\dots\!, J\}$ rotates by an angle $\theta_j \!\in\! [-\pi, \pi)$ about a fixed mechanical axis $\kvec_j \!\in\! \Sp^2$ in its local link frame. By Rodrigues' formula, the local 3D link rotation $\Rot_j(\theta_j)\! =\! \exp(\theta_j [\kvec_j]_\times) \!\in\! \SO(3)$ lies in a 1D Lie subgroup of $\SO(3)$ isomorphic to the planar rotation group $\SO(2)$ and the unit circle $\Sp^1$. Rather than representing $\theta_j$ as a scalar (which introduces artificial boundary kinks and distorts periodic angular distances) or over-parameterizing $\Rot_j(\theta_j)$ as a full unit quaternion $\q_j \!\in\! \Sp^3$, we embed each revolute joint directly onto $\Sp^1$:
\begin{equation}
    \xj = \bigl[\cos\theta_j,\; \sin\theta_j\bigr]^{\top} \in \Sp^1,
    \label{eq:hinge_joint}
\end{equation}
where $\Sp^1 \!=\! \{\x \!\in\! \R^2 \mid \x^\top \x \!=\! 1\}$. This leads to our minimal geometric state space for dexterous robot hands:

\begin{definition}[\handmodel]
\label{def:minimal_hand_manifold}
The intrinsic articulation space of a dexterous robotic hand with $J$ revolute joints is the $J$-dimensional Clifford torus (product circle manifold or $J$-torus) isometrically embedded in $\R^{2J}$:
\begin{equation}
    \x = (\x_1, \ldots, \x_J) \in \Man = (\Sp^1)^J \subset \R^{2J}.
    \label{eq:product_manifold}
\end{equation}
\end{definition}

Equipped with the normalized product Riemannian metric $\ip{\uvec, \vvec}_{\x} = \sum_{j=1}^J \uj^\top \vj$ inherited from the canonical ambient inner product on $\R^2$, $\Man = (\Sp^1)^J$ is a compact, smooth, flat Riemannian manifold with zero sectional curvature everywhere and closed-form differential operators:

\begin{figure}[t]
    \centering
    \includegraphics[width=\columnwidth]{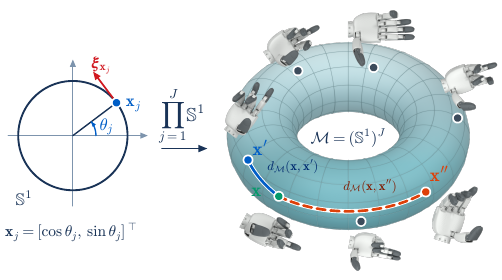}
    \vspace{-4mm}
    \caption{
        \textbf{\handmodel}: Our minimial robot hand articulation parameterization and the intrinsic geodesic distance $\distM(\x, \xprime)$ between two dexterous hand configurations $\x, \xprime \in \Man = (\Sp^1)^J$.
    }
    \label{fig:minimal_hand}
    \vspace{-4mm}
\end{figure}

\paragraph{Riemannian operators on the revolute torus $\Man \!=\! (\Sp^1)^J$}
\label{prop:torus_operators}
For $\x \!=\! (\x_1, \dots, \x_J) \!\in\! \Man$, each factor's tangent space $\Tang_{\xj}\Sp^1$ is spanned by the unit tangent $\tvec_{\xj} \!=\! [-\sin\theta_j, \cos\theta_j]^\top$, giving $\Tang_{\x}\Man\! =\! \bigoplus_{j=1}^J \Tang_{\xj}\Sp^1$. For an ambient gradient $\gvec \!=\! \egrad_{\x} f(\x) \in \R^{2J}$, a tangent vector $\vvec$ with velocity $\omega_j \!=\! \tvec_{\xj}^\top \vj$, and $\xprime \!\in\! \Man$ ($\xjprime \neq -\xj$), the componentwise tangent projection (\texttt{egrad2rgrad}), exponential/logarithmic maps, and geodesic distance are given in closed form by (extended exposition in \cref{app:riemannian_geometry}):
\begin{align}
    \Proj_{\xj}(\gj) &= \left(\Imat_2 - \xj\xj^\top\right)\gj = \left(\tvec_{\xj}^\top \gj\right)\tvec_{\xj}, \label{eq:egrad2rgrad_s1} \\
    \Exp_{\xj}(\vj) &= \cos(\omega_j)\,\xj + \sin(\omega_j)\,\tvec_{\xj}, \label{eq:exp_map_s1} \\
    \Log_{\xj}(\xjprime) &= \operatorname{atan2}\!\left(\tvec_{\xj}^\top \xjprime,\; \xj^\top \xjprime\right)\tvec_{\xj}, \label{eq:log_map_s1} \\
    \distMp^{p}(\x, \xprime) &\!=\! %
    \sum_{j=1}^{J} \arccos\!\left(\xj^\top \xjprime\right)^p \!=\! 
    \sum_{j=1}^{J} \abs{\theta_j - \theta'_j}^p_{2\pi}. \nonumber
\end{align}
\handmodel~serves superior performance to the quaternions $(\Sp^3)^J$ used in~\cite{he2024nrdf,liu2026handf} for robotic hands, by eliminating the off-axis drift as we prove in~\cref{app:off_axis_drift}. %

\subsection{Energy-Based Generalized Dexterous NDFs}
\label{subsec:ndf_ebm}
Let $\Obj$ denote a 3D object represented by a latent shape code $\zO \!\in\! \R^{d_z}$ ($d_z \!=\! 64$, encoded for example via DeepSDF~\cite{park2019deepsdf}). For a robot hand embodiment $e \in \EmbodSet$ with configuration manifold $\Mane \!=\! (\Sp^1)^{J_e}$, let $\ZeroSet_e(\Obj) \subset \Mane$ denote the submanifold of physically valid, possibly contact-feasible hand configurations interacting with $\Obj$. Inspired by HaNDF~\cite{liu2026handf} and the neural distance fields~\cite{chibane2020ndf,tiwari2022pose,he2024nrdf,yu2026nrmf}, we implicitly represent $\ZeroSet_e(\Obj)$ as the zero-level set of a parametric neural scalar field $\fndf(\cdot \mid \Obj, e) : \Mane \!\to\! \Rp$:
\begin{equation}
    \ZeroSet_e(\Obj) = \left\{\x \in \Mane \;\middle|\; \fndf(\x \mid \Obj, e) = 0 \right\},
    \label{eq:zero_level_set}
\end{equation}
where $\fndf(\x \mid \Obj, e)$ parameterized by $\Params$ predicts the unsigned geodesic distance from any query configuration $\x \in \Mane$ to the closest valid configuration on $\ZeroSet_e(\Obj)$:
\begin{equation}
    \fndf(\x \mid \Obj, e) \approx \min_{\xprime \in \ZeroSet_e(\Obj)} \distMe(\x, \xprime),
    \label{eq:neural_distance_field}
\end{equation}
where $\distMe\!:=\!d_{\Man_e,2}$.
Configurations outside the zero-level set are termed off-manifold (or negative) configurations:
\begin{equation}
    \xneg \in \Mane \setminus \ZeroSet_e(\Obj), \quad \fndf(\xneg \mid \Obj, e) > 0.
    \label{eq:negative_samples}
\end{equation}

\paragraph{Energy-based formulation and score}
Inspired by~\cite{liu2026handf}, we cast generalized Riemannian NDFs within the framework of Energy-Based Models (EBMs) on compact manifolds~\cite{debortoli2022riemannian}. Specifically, $\fndf(\x \mid \Obj, e)$ defines an intrinsic potential energy $\Energy(\x \mid \Obj, e) \triangleq \fndf(\x \mid \Obj, e)$, inducing a Gibbs--Boltzmann probability density with respect to the Riemannian volume measure $\dvol(\x)$ on $\Mane$:
\begin{equation}
    p_{\beta}(\x \mid \Obj, e) = \frac{1}{\PartFn(\beta, \Obj, e)} \exp\!\left(-\beta\,\fndf(\x \mid \Obj, e)\right),
    \label{eq:ebm_density}
\end{equation}
where $\beta > 0$ is the inverse temperature and
\begin{equation}
    \PartFn(\beta, \Obj, e) = \int_{\Mane} \exp(-\beta \fndf(\x \mid \Obj, e))\,\dvol(\x) < \infty \nonumber
\end{equation}
is well-defined because $\Mane = (\Sp^1)^{J_e}$ is compact with finite volume $(2\pi)^{J_e}$. This energy-based formulation enjoys a fundamental property linking the \emph{geometric score function} $\rgrad_{\x} \log p_\beta(\x \mid \Obj, e)$ to exact geodesic projection: 
\begin{proposition}[Eikonal Score Identity]
\label{prop:eikonal_ebm}
Suppose $\fndf(\x \mid \Obj, e)$ is the exact Riemannian distance field to a closed submanifold $\ZeroSet_e(\Obj) \subset \Mane$ and $p=2$. Then at any regular point
outside the cut locus $\mathrm{Cut}(\ZeroSet_e(\Obj))\cup\ZeroSet_e(\Obj)$ where the nearest projection $\xstar$ is unique, it holds (proof in~\cref{app:proof}):
    \begin{align}
    &\norm{\rgrad_{\x}\fndf(\x \mid \Obj, e)}_{\x} = 1\label{eq:eikonal_score}\\
        &\rgrad_{\x} \log p_\beta(\x \mid \cdot) \!=\! -\beta\,\rgrad_{\x}\fndf(\x \!\mid\! \cdot) \!=\! \beta\,\frac{\Log_{\x}(\xstar)}{\distMe(\x, \xstar)}.
    \nonumber
    \end{align}
    \cref{eq:eikonal_score} gives the Riemannian Eikonal equation the score, respectively. Note $\rgrad_{\x}\log \PartFn(\beta, \Obj, e)=0$.
\end{proposition}

\begin{figure}[t]
    \centering
    \includegraphics[width=\columnwidth]{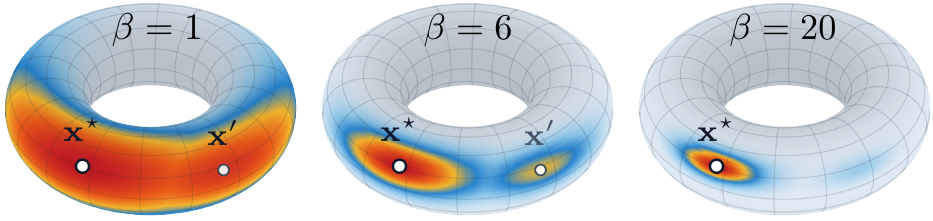}
    \caption{
        Tempered posteriors $\mu_\beta$ on a torus for varying $\beta$. \vspace{-3mm}
    }
    \label{fig:betas}
\end{figure}

\paragraph{Tempered geometric posteriors}
The inverse temperature $\beta$  allows for \emph{tempered} posterior distributions whose density is controlled. When $\beta = 1$, the posterior density coincides with the original posterior. 
However, as $\beta \to \infty$, the sequence of tempered probability measures
\begin{equation}
\mu_\beta(\mathrm{d}\x) = p_\beta(\x \mid \Obj, e)\,\dvol(\x)
\end{equation}
converges to a probability measure supported on the zero-level set $\ZeroSet_e(\Obj)$ \cite{hwang1980laplace,gelfand1991recursive,birdal2018bayesian}. 
This important property implies that, for large enough $\beta$, a random sample drawn from the tempered posterior would be close to the  optimum and can be used as a MAP estimate.
\cref{fig:betas} illustrates this phenomenon on a simple bimodal von-Mises mixture density on $\mathbb{S}^1\times\mathbb{S}^1$: when $\beta = 1$ we observe that both modes are visible, but when $\beta = 20$ the mode on the right vanishes and the distribution concentrates around the mode.

\paragraph{Projection and sampling (ATGP)}
We unify manifold projection (denoising) and sampling (generation) on $(\Sp^1)^{J_e}$ into a stochastic \emph{\textbf{A}daptive \textbf{T}empered \textbf{G}eodesic \textbf{P}rojection}~\cite{liu2016stochastic,birdal2018bayesian,birdal2019probabilistic} guided by $p_\beta(\x \!\mid\! \Obj, e)$ (\cref{eq:ebm_density}). At iteration $t$, we perturb the ambient gradient $\egrad_{\x}\fndf(\x^{(t)} \!\mid\! \cdot)$ with isotropic Gaussian noise $\xib^{(t)} \!\sim\! \mathcal{N}(\mathbf{0}, \Imat_{2J_e})$ and project onto the tangent space $\Tang_{\x^{(t)}}\Mane$ via $\Proj_{\x^{(t)}}$ (\cref{eq:egrad2rgrad_s1}) to obtain the tempered Riemannian gradient $\gvec_\beta^{(t)}$, which then drives the distance-adaptive geodesic update:
\begin{align}
    \gvec_\beta^{t} &= \Proj_{\x^{t}}\!\left(\egrad_{\x}\fndf(\x^{t} \mid \Obj, e) + \sqrt{\frac{2}{\beta}}\,\xib^{t}\right), \label{eq:riemannian_langevin} \\
    \x^{t+1} &= \Exp_{\x^{t}}\!\left(-\eta_t\,\fndf(\x^{t} \mid \Obj, e)\,{\gvec_\beta^{t}}\right), 
    \label{eq:riemannian_descent}
\end{align}
where $\eta_t \!\in\! (0, 1]$ is a step-size schedule. Scaling the step by the prediction $\fndf$ automatically takes large geodesic steps far from the manifold and fine damped ones near $\ZeroSet_e(\Obj)$. 
\begin{remark}[Locality \& Diversity]
\label{rem:locality_diversity}
For finite $\beta > 0$, \cref{eq:riemannian_langevin,eq:riemannian_descent} perform stochastic geodesic exploration (\textbf{sampling}) across modes (basins) of $p_\beta(\x \mid \Obj, e)$ (\emph{diversity}). As $\beta \!\to\! \infty$, the noise vanishes ($\gvec_\beta^{(t)} \!\to\! \rgrad_{\x}\fndf(\x^{(t)} \mid \Obj, e)$), recovering deterministic, (unnormalized) adaptive-step \textbf{projection} of~\cite{he2024nrdf,yu2026nrmf,liu2026handf}  (\emph{locality}).
\end{remark}
\paragraph{Architecture}
To meet the computational demands of downstream RL rollouts and MPC sampling, we model the scalar field using a conditional MLP (with 8 layers and 4.06M parameters), which offers greater efficiency and broader applicability than other generative priors, such as diffusion models (described in Appendix~\cref{app:addtional_experiments}).

\subsection{Training}
\label{subsec:training}
To ensure training an accurate object-aware field, we position 3D object geometry in the center with three synergistic roles: (a) constructing a dense reference grasp pool from sparse manipulation datasets, (b) supervising cross-embodiment alignment without requiring hands to grasp identical objects, and (c) generating informative negative samples by excluding geometrically similar objects.

\paragraph{Losses}
Given training tuples $(\x, \Obj, e)$ sampled from our hybrid training distribution over embodiments $e \in \EmbodSet$, objects $\Obj$, and configurations $\x \in \Mane$, we optimize the network parameters $\Params$ by minimizing the composite loss:
\begin{equation}
    \Loss(\Params) = \LossDist(\Params) + \gamma\,\LossDir(\Params) + \lambda\,\LossAlign(\Params),
    \label{eq:total_loss}
\end{equation}
where $\LossDist(\Params)$ supervises the distance prediction against our object-geometry-pooled NN target, $\LossDir(\Params)$ aligns the manifold gradient with the geodesic direction toward the selected pooled reference, and $\LossAlign(\Params)$ enforces cross-embodiment latent consistency, weighted by hyperparameters $\gamma, \lambda > 0$. We now define each term in detail.

\paragraph{Object-aware distance loss $\LossDist$}
Hands can manipulate an object from diverse approach directions, contact regions, and wrist orientations~\cite{zhang2024graspxl}. However, recorded robotic manipulation sequences for any single object $\Obj$ cover only a sparse subset of feasible grasps $\GraspSet_{\Obj} \subset \Mane$. Training an NDF against the naive single-object nearest-neighbor distance $\dnn(\x, \Obj)$~\cite{he2024nrdf,liu2026handf} causes severe false-negative corruption: physically valid grasps that happen to be unrecorded for $\Obj$ are assigned large positive distance targets, distorting the zero-level set $\ZeroSet_e(\Obj)$.

Our key insight is that surface geometry, with an appropriate object encoding, can be used to cluster similar objects into a positive grasp pool with closely aligned grasp configuration manifolds, while dissimilar objects form a negative grasp pool that provides anchors for negative hand configurations during distance field training.
We quantify geometric {dissimilarity} between objects $\Obj$ and $\Objp$ via the Euclidean distance in latent shape space: $\dobj(\Obj, \Objp) = \norm{\zO - \zOp}_2$.
Let $\Neigh_K(\Obj)$ denote the set of $K$ training objects with the smallest $\dobj(\Obj, \Objp)$. We construct the \emph{augmented reference grasp pool} $\Pool_K(\Obj)$ for embodiment $e$ by taking the union of recorded configurations across $\Obj$ and its $K$ geometric nearest neighbors:
\begin{equation}
    \Pool_K(\Obj) = \GraspSet_{\Obj} \cup \bigcup_{\Objp \in \Neigh_K(\Obj)} \GraspSet_{\Objp}.
    \label{eq:og_grasp_pool}
\end{equation}
For any query configuration $\x \in \Mane$ (corresponding to joint angles $\thetab \in [-\pi, \pi)^{J_e}$), we define the \emph{object-geometry-based distance to NN} ($\ogdnn$) and the corresponding nearest valid configuration $\xstar\in \Pool_K(\Obj)$ as the minimizer
of the mean per-joint geodesic distance over $\Pool_K(\Obj)$. The distance regression loss $\LossDist$ is then formulated as the $L_p$ discrepancy (we use $p=1$ whereas \cite{he2024nrdf} uses $p=2$):
\begin{equation}
    \LossDist(\Params) = \E_{(\x, \Obj, e)} \Big[\, \big\|\fndf(\x \mid \Obj, e) - \ogdnn(\x, \Obj)\big\|_p \,\Big]. \nonumber
\end{equation}

\paragraph{Score direction matching loss ($\LossDir$)}
Supervising scalar distances alone (via $\LossDist$) does not guarantee smooth or accurate first-order derivatives $\rgrad_{\x}\fndf$, especially in high-dimensional joint spaces where finite sample density can induce local spurious stationary points. Inspired by recent flow diffusion models~\cite{lipman2023flow,song2021scorebased}, their geometric counterparts~\cite{debortoli2022riemannian,chen2024flow,nadar2026posedflow}, and our score perspective in~\cref{prop:eikonal_ebm}, we ask the negative Riemannian gradient at any off-manifold configuration $\x \in \Mane \setminus \ZeroSet_e(\Obj)$ to align with the logarithmic map $\Log_{\x}(\xstar) \in \Tang_{\x}\Mane$ pointing along the shortest geodesic to $\xstar$ (\cref{eq:log_map_s1}), supervising the intrinsic tangent direction directly via the cosine-similarity:
\begin{equation}
    \LossDir(\Params) = \E_{(\x, \cdot)} \left[ 1 - \frac{\ip{-\rgrad_{\x}\fndf(\x \mid \cdot),\, \Log_{\x}(\xstar)}_{\x}}{\norm{\rgrad_{\x}\fndf(\x \mid \cdot)}_{\x}\,\norm{\Log_{\x}(\xstar)}_{\x}} \right].\nonumber
\end{equation}
Note that computing $\LossDir(\Params)$ during training requires second-order mixed derivatives $\egrad_{\Params}\Proj_{\x}(\egrad_{\x}\fndf)$, which are evaluated analytically thanks to our lightweight MLP architecture and the linear projection in \cref{eq:egrad2rgrad_s1}.

\paragraph{Cross-embodiment alignment ($\LossAlign$)}
Beyond constructing reference grasp pools, we use $\ogdnn$ to supervise latent feature alignment across embodiments. For each embodiment $e \!\in\! \EmbodSet$, a lightweight MLP adapter $\Adap \!:\! \Mane \!\to\! \R^D$ is trained to map a given hand configuration $\x$ to a latent articulation code $\hfeat_e \!=\! \Adap(\x)$. A shared predictor $\Pred$ combines this code with the projected object embedding $\Wmat\zO$ to predict the geodesic distance:
\begin{equation}
    \fndf(\x \mid \Obj, e) = \Pred\!\left(\hfeat_e + \Wmat\zO\right).
    \label{eq:shared_field}
\end{equation}
We align $\hfeat_e$ prior to object condition so that the shared latent space represents hands in a morphology-invariant manner. At inference, only the target hand's adapter is used.

Because different hands in the training set manipulate different objects or lack paired grasps, we use object geometry to guide cross-embodiment alignment. For a query configuration $\x$ on object $\Obj$, we retrieve the $K_a$ nearest objects $\Neigh_{K_a}(\Obj, e)$ from other embodiments using the shape distance $\dobj(\Obj, \Objp)$. For each retrieved object $\Objp$, we select a configuration from another embodiment with a matching $\ogdnn$ value and pass it through its own adapter to obtain a normalized latent code $\htilde_{\Objp}$ (\cref{app:alignment_target_retrieval}), where $\htilde = \hfeat / \norm{\hfeat}_{\mathrm{rms}}$ denotes root-mean-square normalization ($\norm{\hfeat}_{\mathrm{rms}} = \frac{1}{\sqrt{D}}\norm{\hfeat}_2$). We align the normalized query code $\htilde_e$ with the mean latent target $\hbarfeat = \frac{1}{K_a} \sum_{\Objp \in \Neigh_{K_a}} \htilde_{\Objp}$ via
\begin{equation}
    \LossAlign(\Params) = \E_{(\x, \Obj, e)} \Big[\, \norm[\big]{\htilde_e - \hbarfeat}_2 \,\Big].
    \label{eq:alignment_loss}
\end{equation}

\paragraph{Zero-shot transfer to unseen embodiments}
To enable zero-shot generalization to a never-seen robotic hand $e' \notin \EmbodSet$ (such as the Sharpa hand) without interaction demonstrations, we first explicitly align the 3D fingertip positions of the unseen hand with those of the known hands in physical space via forward kinematics, keeping the shared predictor and known adapters frozen. We then pass the matching known-hand configurations (guided by the object) through their respective adapters, compute their mean $\hbarfeat = \frac{1}{\abs{\EmbodSet}} \sum_{e \in \EmbodSet} \htilde_e$, and train a lightweight MLP adapter $A_{e'}$ to project the unseen hand onto $\hbarfeat$ through the loss:
\begin{equation}
    \Loss_{\mathrm{adapt}}(A_{e'}) = \E \Big[\, \norm[\big]{\htilde_{e'} - \hbarfeat}_2 \,\Big].
    \label{eq:zeroshot_adapter_loss}
\end{equation}
Composing the resulting adapter $A_{e'}$ with $\Pred$ in \cref{eq:shared_field} immediately yields a differentiable distance field for geodesic denoising on the novel hand.

\paragraph{Geometry-guided negative sampling}
To generate informative off-manifold configurations (\cref{eq:negative_samples}), we combine local wrapped Gaussian tangent perturbations $\Exp_{\x_0}(\vvec)$ around on-manifold grasps $\x_0 \in \Pool_K(\Obj)$ with hard negatives constructed from donor grasps on objects strictly outside the query's geometry neighborhood. Donor grasps are transformed into the candidate via finger recombination and fingertip retargeting. Every candidate is supervised by its continuous $\ogdnn$ distance (Details in \cref{app:geometry_sampling}).

\vspace{-1mm}
\section{Applications \& Experiments}
\vspace{-1mm}
We incorporate \method{} into dexterous hand denoising, pose generation, RL-based imitation learning, model predictive control, and dexterous grasping, and evaluate its generalization to an unseen hand embodiment.

\begin{table*}[h]
\centering
\footnotesize
\setlength{\tabcolsep}{3pt}
\caption{Comparison of dexterous hand denoising results. We implement NRDF~\cite{he2024nrdf} and HaNDF~\cite{liu2026handf} for robot hands using their quaternion parameterization. We also implement VAE-based prior from HMP \cite{duran2024hmp} for comparason. The best results are shown in bold.}

\resizebox{\ifdim\width>\textwidth\textwidth\else\width\fi}{!}{%
\begin{tabular}{l cccc cccc cccc}
\toprule
& \multicolumn{4}{c}{$d_{\mathrm{NN}}$ ($^\circ$) $\downarrow$} & \multicolumn{4}{c}{$\Delta q$ ($^\circ$) $\downarrow$} & \multicolumn{4}{c}{MPJPE (mm) $\downarrow$} \\
\cmidrule(lr){2-5} \cmidrule(lr){6-9} \cmidrule(lr){10-13}
Hand & NRDF\cite{he2024nrdf} & HaNDF\cite{liu2026handf} & HMP\cite{duran2024hmp} & DexNDF (ours) & NRDF\cite{he2024nrdf} & HaNDF\cite{liu2026handf} & HMP\cite{duran2024hmp} & DexNDF (ours) & NRDF\cite{he2024nrdf} & HaNDF\cite{liu2026handf} & HMP\cite{duran2024hmp} & DexNDF (ours) \\
\midrule
Inspire & 21.1 & 19.3 & 21.7 & \textbf{15.4} & 25.6 & 24.8 & 26.3 & \textbf{21.3} & 8.0  & 7.2  & 8.1  & \textbf{6.1} \\
Allegro & 20.1 & 17.0 & 20.5 & \textbf{14.6} & 24.5 & 22.8 & 25.1 & \textbf{20.3} & 22.6 & 21.4 & 24.4 & \textbf{19.1} \\
XHand   & 26.0 & 18.0 & 25.0 & \textbf{16.6} & 32.2 & 27.7 & 31.4 & \textbf{25.0} & 24.6 & 20.1 & 23.6 & \textbf{17.7} \\
Shadow  & 19.7 & 22.6 & 17.8 & \textbf{14.7} & 23.0 & 26.0 & 21.5 & \textbf{19.1} & 14.0 & 15.0 & 13.4 & \textbf{11.9} \\
\midrule
Mean    & 21.7 & 19.2 & 21.2 & \textbf{15.3} & 26.3 & 25.3 & 26.1 & \textbf{21.4} & 17.3 & 15.9 & 17.4 & \textbf{13.7} \\
\bottomrule
\end{tabular}%
}
\vspace{-5mm}
\label{tab:denoising}
\end{table*}

\paragraph{Datasets}
We use a wide range of dexterous hand datasets from diverse sources, many of which are generated through physical retargeting and rollouts using human hand-object interaction datasets. These include DexManipNet~\cite{li2025maniptrans}, SPIDER~\cite{pan2025spider}, CMapDataset~\cite{wei2025mathcal}, and HRDexDB~\cite{lim2026hrdexdb}. Broadly, these datasets draw on hand-object interaction datasets such as DexYCB~\cite{chao2021dexycb}, HOT3D~\cite{banerjee2025hot3d}, HRDexDB-human~\cite{lim2026hrdexdb}, OakInk~\cite{yang2022oakink}, and OakInk-v2~\cite{zhan2024oakink2}. We also include HOI4D~\cite{liu2022hoi4d} as a supplementary source of egocentric data for imitation learning. See \cref{app:implementation_and_applications} for details. %

\paragraph{Applications} We now describe the five applied scenarios:

\noindent \textbf{(1)} We study \textbf{dexterous denoising} and  \textbf{pose generation} on a training set obtained from  four hand embodiments: DexManipNet (Inspire), SPIDER (Inspire, Xhand, and Allegro), and CMapDataset (Shadow). We apply a finger-contact filter to ensure that all extracted poses involve hand-object contact. The training set contains 296K poses across 1,431 objects, while the test set contains 37K poses across 167 objects. The training and test sets have no objects in common, so all results reported are based on novel objects.

\noindent \textbf{(2)} 
We use our pre-trained \method{} as a prior for RL-based \textbf{imitation learning}, with the policy trained using rewards computed in the IsaacLab simulation environment. We adopt ManipTrans~\cite{li2025maniptrans} with PPO~\cite{schulman2017proximal} and a residual policy. However, we found that ManipTrans's pre-trained hand-motion imitator degrades performance on novel objects (with additional comparisons in~\cref{app:addtional_experiments}). To ensure fair comparisons, we set the imitator's weight to zero to improve baseline performance. We also found that the finger-tracking reward leads to several failure modes in the baselines, so we primarily use object-based rewards during policy training (also see~\cref{app:addtional_experiments}). We incorporate our prior as an additional reward term as follows:
\begin{equation}
r = r^{\text{task}} + w\, g \exp\!\big(-k\, \distM(\x^{t}, \x^{t+T})\big),
\label{eq:rl_reward_dexndf}
\end{equation}
where $\x^{t+T}$ is obtained by projecting $\x^{t}$ via~\cref{eq:riemannian_descent}. $w$ denotes prior weights, $g$ denotes contact gate, and $k$ is decay rate. Evaluations use human demonstrations from HOT3D~\cite{banerjee2025hot3d} and HOI4D~\cite{liu2022hoi4d} with 4K test rollouts. 

\noindent \textbf{(3)} We apply our \method{} to \textbf{sampling-based model predictive control} (MPC), incorporating it into the sampling cost of MuJoCo~\cite{todorov2012mujoco}, providing an explicit dynamics model, through Riemannian projection, using~\cref{eq:rl_reward_dexndf}. Success rate and AUC are evaluated on HOT3D\cite{banerjee2025hot3d}.

\noindent \textbf{(4)} To enable \textbf{dexterous grasping} aiming to generate cross-embodiment grasps that successfully hold objects, we incorporate our prior into two main baselines, CEDex~\cite{wu2026cedex} and DRO-Grasp~\cite{wei2025mathcal}, as an additional cost term during their hand optimization stages.
Grasp success is evaluated in simulation with HRDexDB\cite{lim2026hrdexdb} dataset. %

\noindent \textbf{(5)} We further demonstrate \textbf{zero-shot generalization} to the unseen Sharpa hand, by training a lightweight-MLP using $\Loss_{\mathrm{adapt}}$, and using the shared \method{}, which is frozen across denoising, generation, and RL-based manipulation tasks. The test dataset for generation/denoising is derived from SPIDER. Details of the adaptation process are provided in Appendix~\cref{app:implementation_and_applications}.%

We provide more detailed benchmark and implementation details, together with algorithm in Appendix \cref{app:implementation_and_applications}.

\paragraph{Evaluation metrics}
We use $\Delta q$ (degrees) and $\MPJPE$ (mm) to measure deviation from the source pose, and $d_{\mathrm{NN}}$ to measure the distance to the nearest pose on the object-specific grasp manifold. In ablations, we also report category-level $d_{\mathrm{NN}}$ evaluating the contribution of the object-geometry based grasp pooling. In generation, we use $\APD$ to measure diversity and $\FID$ to assess distributional similarity to reference poses. For RL results, we report manipulation success rate based on the object's final position. In MPC, we use tracking success rate and $\AUC$ to evaluate object trajectory tracking. For grasping, holding rate assesses the success of generated grasps to hold objects.

\subsection{Results}
\label{sec:results_main_paper}
\paragraph{Dexterous hand denoising}
We evaluate \method{} on dexterous hand denoising by refining noisy hand configurations through iterative geodesic projection. We adapt NRDF~\cite{he2024nrdf}, HaNDF~\cite{liu2026handf}, and the VAE-based HMP prior~\cite{duran2024hmp} to robot hands, retaining the quaternion parameterizations of NRDF and HaNDF (more details in Appendix \cref{app:implementation_and_applications}). Since these baselines do not support cross-embodiment learning, we follow their official training settings and train a separate model for each of the four hands.

\begin{figure}[t]
    \centering
    \includegraphics[width=\columnwidth]{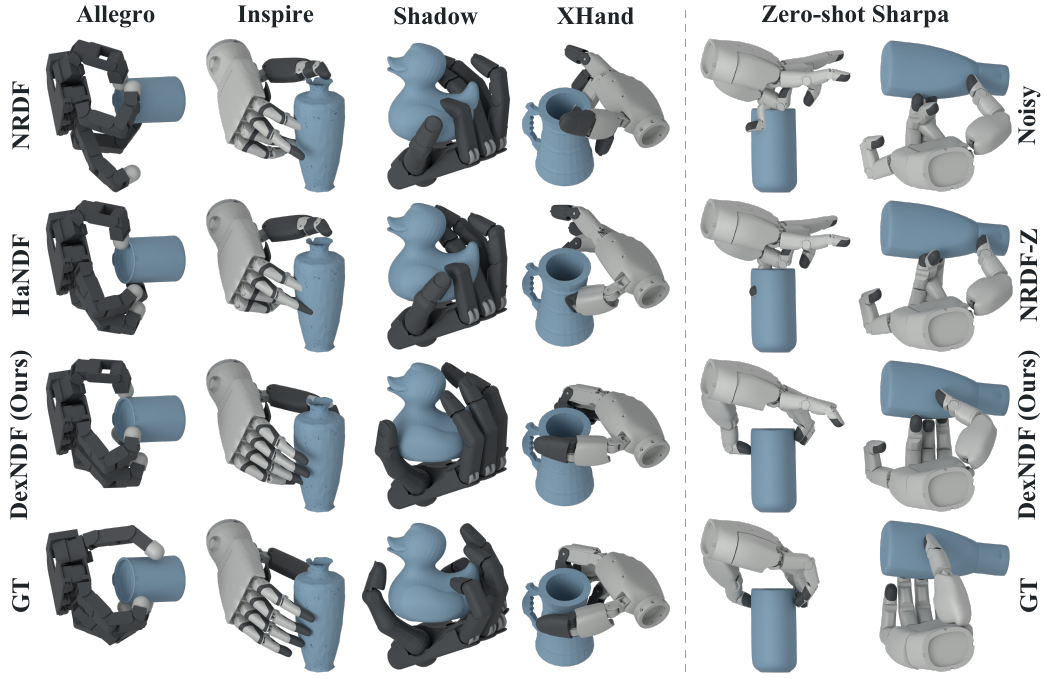}
    \caption{
        Qualitative results for dexterous hand denoising. \textbf{(left)} Our \method{} produces the most visually plausible hand denoising results. \textbf{(right)} The zero-shot transfer results on the Sharpa hand show a strong ability to generalize denoising to an unseen hand.\vspace{-3mm}
    }
    \label{fig:dexter_denoise}
\end{figure}

On unseen objects, \method{} achieves the lowest errors across all four embodiments and metrics (\cref{tab:denoising}). Compared with HaNDF, the strongest baseline on average, \method{} reduces mean both $d_{\mathrm{NN}}$ and $\Delta q$ by $4^\circ$, and MPJPE from $15.9$ to $13.7$\,mm.
We also provide qualitative results in~\cref{fig:dexter_denoise}, where the proposed prior provides more visually plausible hand denoising results.

\paragraph{Dexterous pose generation}
We evaluate our ATGP (\cref{eq:riemannian_langevin,eq:riemannian_descent})'s ability to balance diversity and locality, controlled by the inverse temperature $\beta$, in a dexterous hand pose generation task.
We also directly compare the proposed method with NRDF~\cite{he2024nrdf} and HaNDF~\cite{liu2026handf} (same retrained models as denoising) in terms of generalization fidelity, diversity, and distribution distance.%

\begin{table}[t]
\centering
\footnotesize
\setlength{\tabcolsep}{4pt}
\caption{Dexterous pose generation results measured by $d_{\mathrm{NN}}$ (fidelity), APD (diversity) and FID (distribution alignment, reported in units of $10^{-3}$\,m$^2$).}
\vspace{-1.5mm}
\label{tab:generation}
\begin{tabular}{lccc}
\toprule
Method & $d_{\mathrm{NN}}$ ($^\circ$) $\downarrow$ & APD (cm) $\uparrow$ & FID $\downarrow$ \\
\midrule
NRDF~\cite{he2024nrdf}     & 24.7 & \textbf{1.98} & 12.4 \\
HMP~\cite{duran2024hmp}    & 23.9 & 1.44 & \underline{1.6} \\
G-Hop~\cite{ye2024g}       & 17.9 & 0.52 & 5.3
\\
HaNDF~\cite{liu2026handf}  & 21.9 & 1.52 & 11.1 \\
\midrule
Ours (HaNDF-sampling)            & \underline{16.6} & 1.43 & 13.3 \\
Ours (ATGP, $\beta = 130$)    & 20.4 & \underline{1.95} & \textbf{1.4} \\
Ours (ATGP, $\beta = 300$)    & \textbf{16.5} & 1.54 & 8.0 \\
Ours (ATGP, $\beta = 10K$)  & 16.7 & 1.44 & 13.3 \\
\bottomrule
\end{tabular}
\vspace{-3mm}
\end{table}

\begin{figure}[h]
    \centering
    \vspace{-3mm}
    \includegraphics[width=\columnwidth]{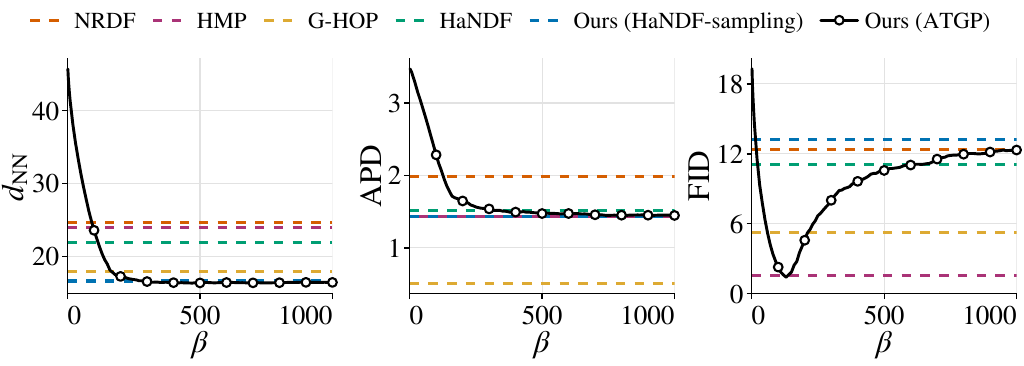}
    \caption{
        Dexterous pose generation results with different inverse temperature for diffusion term.\vspace{-2mm}
    }
    \label{fig:langevin_beta_curve}
\end{figure}

We provide mean results across four hands in~\cref{tab:generation}, together with the curve for different inverse temperatures shown in~\cref{fig:langevin_beta_curve}. We also provide per-hand results in~\cref{app:addtional_experiments}. We observe that HaNDF-sampling achieves low $d_{\mathrm{NN}}$ but insufficient diversity and poor distributional alignment, as measured by APD and FID. By reducing the inverse temperature, we observe a significantly better sampling for ATGP, also shown in~\cref{fig:langevin_beta_curve}. At a moderate $\beta=130$, our method achieves higher $d_{\mathrm{NN}}$ but much higher APD and lower FID than HaNDF-sampling. Note that NRDF achieves the highest APD, yet accompanied by worse $d_{\mathrm{NN}}$ and FID this may indicate generation failures involving implausible poses.
Note that, our results also identify a regime where FID is low, yet APD or $d_\mathrm{NN}$ could both be high, challenging the quality of FID as a measure. 

\paragraph{RL-based imitation learning}
\label{sec:rl_based_dex_mani}
By incorporating the proposed \method{} into RL-based dexterous manipulation with ManipTrans~\cite{li2025maniptrans} as the baseline, policy learning benefits from strong robot-hand-specific prior knowledge and achieves better performance. We implement dexterous-hand versions of AMP~\cite{peng2021amp} and NRDF~\cite{he2024nrdf} as direct prior comparisons.
AMP uses an adversarial prior trained during RL policy learning to distinguish generated poses from those in the training pool, without explicitly learn their distance. NRDF uses full quaternions, which may be poorly suited to hinge joints. We report the results in~\cref{tab:robot_hands}.

\begin{table}[t]
\centering
\caption{Imitation success rates (\%) on HOT3D~\cite{banerjee2024introducing}
and HOI4D~\cite{liu2022hoi4d} across four robotic hand embodiments.}
\vspace{-1.5mm}
\label{tab:robot_hands}
\resizebox{\columnwidth}{!}{%
\begin{tabular}{llcccc}
\toprule
\textbf{Metric} & \textbf{Method} & \textbf{Inspire} & \textbf{Allegro}
               & \textbf{XHand} & \textbf{Shadow} \\
\midrule
\multirow{4}{*}{Success (\%) $\uparrow$}
  & ManipTrans\cite{li2025maniptrans} & 64.8 & 59.6 & 57.8 & 48.8 \\
  & + AMP\cite{peng2021amp} & 68.2 & 63.5 & 56.9 & 49.6 \\
  & + NRDF\cite{he2024nrdf} & 66.7 & 63.0 & 59.1 & 50.6 \\
  & + \method{} & \textbf{70.6} & \textbf{65.0} & \textbf{61.6} & \textbf{54.7} \\
\midrule
\multirow{4}{*}{$d_{\mathrm{NN}}$ ($^\circ$) $\downarrow$}
  & ManipTrans\cite{li2025maniptrans} & 9.1 & 	11.8 & 13.3 & 16.5 \\
  & + AMP\cite{peng2021amp} & 8.8 & 11.9 & 12.7 & 16.2\\
  & + NRDF\cite{he2024nrdf} & 8.9 & 11.5 & 12.8 & 	16.2\\
  & + \method{} & \textbf{8.2} & \textbf{11.0} & \textbf{11.7} & \textbf{15.7} \\
\bottomrule
\end{tabular}%
}
\vspace{-3mm}
\end{table}

Our proposed \method{} achieves higher success rate for each arm. Although we can also observe the performance increase of AMP and NRDF (such as AMP increase inspire success rate from 64.8\% to 68.2\%), they still underperform our prior. It is noteworthy that $d_{\mathrm{NN}}$ shows strong alignment with success rate, which means when a method can achieve better $d_{\mathrm{NN}}$, it often achieves higher success rate. This indicates that our dexterous NDF distance is to some extend became a proxy metric for RL policy learning.
We also provide additional results and visualizations in~\cref{app:addtional_experiments,app:more_qualitative_results}.

\vspace{-2mm}
\begin{table}[h]
    \centering
    \caption{Success rates and tracking AUC of physics-based rollouts for MPC.}
    \vspace{-1.5mm}
    \label{tab:spider_tracking}
    \setlength{\tabcolsep}{5pt}
    \resizebox{\columnwidth}{!}{%
    \begin{tabular}{ll ccc}
        \toprule
        & Method & Inspire & Allegro & XHand \\
        \midrule
        \multirow{3}{*}{Success rate $\uparrow$} & SPIDER~\cite{pan2025spider} & 19.6 & 25.0 & 19.6 \\
        & + NRDF~\cite{he2024nrdf} & 21.4 & 25.0 & 23.2 \\
        & + \method{} & \textbf{26.8} & \textbf{30.4} & \textbf{26.8} \\
        \midrule
        \multirow{3}{*}{AUC $\uparrow$} & SPIDER~\cite{pan2025spider} & 54.0 & 62.7 & 58.0 \\
        & + NRDF~\cite{he2024nrdf} & 53.4 & 64.0 & 56.7 \\
        & + \method{} & \textbf{56.4} & \textbf{65.3} & \textbf{58.8} \\
        \midrule
        \multirow{3}{*}{$d_\mathrm{NN}$ ($^\circ$) $\downarrow$} & SPIDER~\cite{pan2025spider} & 10.9 & 11.8 & 10.7 \\
        & + NRDF~\cite{he2024nrdf} & 10.6 & 11.6 & 10.7 \\
        & + \method{} & \textbf{10.2} & \textbf{10.6} & \textbf{9.6} \\
        \bottomrule
    \end{tabular}
    }
    \vspace{-2mm}
\end{table}

\paragraph{Model predictive control (MPC)} We further evaluate the usefulness of our proposed prior within a sampling-based MPC over 56 episodes per hand on HOT3D\cite{banerjee2025hot3d} (with robustness analysis in~\cref{app:addtional_experiments}). We use SPIDER~\cite{pan2025spider} as a representative MPC-based benchmark (based on \cite{xue2025full}) for dexterous hand control. At each replanning step, multiple noisy action samples are generated as candidates using MuJoCo~\cite{todorov2012mujoco} simulator and evaluated with pre-defined cost function. We incorporate the \method{} prior as an additional constraint at every replanning step to guide candidate selection. We report the results in~\cref{tab:spider_tracking}, using tracking success rate and AUC to measure object tracking performance, and $d_{\mathrm{NN}}$ to measure the distance to the manifold. As in~\cref{sec:rl_based_dex_mani}, we also use our dexterous-hand implementation of NRDF~\cite{he2024nrdf} as a comparison prior.

The table shows that the proposed prior improves both success rate and tracking AUC. %
As in~\cref{sec:rl_based_dex_mani}, we also observe a strong correlation between $d_{\mathrm{NN}}$ and success rate, with lower $d_{\mathrm{NN}}$ consistently indicating better physical performance in the simulation environment. We provide additional robustness analysis in~\cref{app:addtional_experiments}.

\paragraph{Dexterous Grasping}
We now aim to enable a hand to grasp an object and maintain a stable hold under external forces. Typically, dexterous grasping methods use a robot hand representation (e.g., a contact field for CEDex~\cite{wu2026cedex} and an interaction matrix for DROGrasp~\cite{wei2025mathcal}) and optimize the hand configuration to hold the object. We apply the prior as an additional constraint and guidance for optimization, and the results are shown in~\cref{tab:dro_handf}. Note that here we use the HRDexDB~\cite{lim2026hrdexdb} dataset, containing different versions of the Allegro and Inspire hands from those used in the other experiments. We therefore refer to them as Allegro v5 (instead of v4 in the other datasets) and Inspire F1 (instead of RH56 in the other datasets) and use a dedicated distance field trained solely on these two embodiments. Note that here we evaluate 1000 MuJoCo grasp trials per hand.

\begin{table}[t]
\centering
\caption{Comparison on the grasp generation task using the HRDexDB~\cite{lim2026hrdexdb} dataset, which contains different versions of the Allegro and Inspire hands from those in the other datasets. We therefore refer to them as Allegro v5 and Inspire F1.}
\vspace{-1.5mm}
\label{tab:dro_handf}
\small
\setlength{\tabcolsep}{5pt}
\begin{tabular}{@{}llcc@{}}
\toprule
Hand & Method
     & $d_\mathrm{NN}$ ($^\circ$) $\downarrow$
     & Hold (\%) $\uparrow$ \\
\midrule
\multirow{4}{*}{Allegro v5}
    & DRO-Grasp \cite{wei2025mathcal}  & 17.8          & 44.9          \\
    & + \method{} & \textbf{12.5} & \textbf{51.7} \\
    &CEDex~\cite{wu2026cedex} &14.4&64.2 \\
    &+ \method{} &\textbf{12.3}& \textbf{67.0}\\
\midrule
\multirow{4}{*}{Inspire F1}
    & DRO-Grasp \cite{wei2025mathcal}  & 14.2          & 41.5          \\
    & + \method{} & \textbf{11.2}  & \textbf{46.1} \\
    &CEDex~\cite{wu2026cedex} &15.8&56.6 \\
    &+ \method{} &\textbf{11.4}&\textbf{62.2} \\
\bottomrule
\end{tabular}
\vspace{-4mm}
\end{table}

\begin{figure}[h]
    \centering
    \includegraphics[width=\columnwidth]{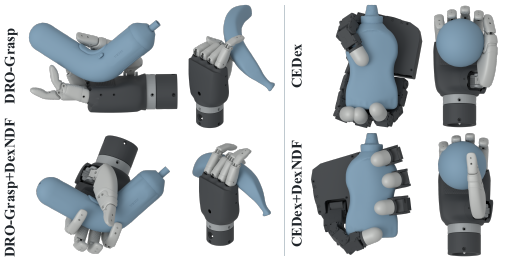}
    \caption{
        Qualitative results for dexterous grasp. Our \method{} generates visually and physically more stable grasps compared with CEDex~\cite{wu2026cedex} and DRO-Grasp\cite{wei2025mathcal}.\vspace{-3mm}
    }
    \label{fig:dex_grasp_qua}
\end{figure}

As shown in~\cref{tab:dro_handf}, the proposed \method{} increases the hold rate of DRO-Grasp from 44.9\% to 51.7\% for the Allegro v5 hand and from 41.5\% to 46.1\% for the Inspire F1 hand. Similar improvements are also observed with the CEDex baseline. We also observe a corresponding decrease in $d_{\mathrm{NN}}$, suggesting that moving hand configurations closer to the manifold is associated with higher grasp success rates. The qualitative results are shown in~\cref{fig:dex_grasp_qua}, where we observe more stable hand grasps with the proposed prior. We provide more experiments and visualizations in Appendix~\cref{app:addtional_experiments} and~\cref{app:more_qualitative_results}, respectively.

\paragraph{Zero-shot transfer}
Thanks to the alignment term shown in~\cref{eq:total_loss}, we can perform zero-shot transfer to unseen embodiments following the adaptation process in~\cref{eq:zeroshot_adapter_loss}, without grasp-specific data for the unseen hand. Here we use Sharpa hand to evaluate the performance. For comparason, we also implement NRDF-Zero-Shot version (detail are in Appendix~\cref{app:implementation_and_applications}). Results are shown in~\cref{tab:sharpa_denoising_mean}.

We observe strong zero-shot transfer performance for the Sharpa hand, with $d_{\mathrm{NN}}$ decreasing from $27.7^\circ$ to $22.9^\circ$, $\Delta q$ from $30.8^\circ$ to $26.6^\circ$, and MPJPE from 18.4\,mm to 14.6\,mm. In contrast, NRDF-Z shows limited performance, with only slight improvements in denoising. We provide additional RL-based imitation learning results for zero-shot transfer in Appendix~\cref{app:addtional_experiments}. We also show qualitative results for zero-shot transfer in both~\cref{fig:teaser} and right half of ~\cref{fig:dexter_denoise}.
\vspace{-1.5mm}
\begin{table}[h!]
\centering
\caption{Zero shot denoising results for Sharpa hand. NRDF-ZS means our implemented NRDF-Zero-Shot version.}
\label{tab:sharpa_denoising_mean}
\vspace{-1.5mm}
\begin{tabular}{l ccc}
\toprule
 & $d_{\mathrm{NN}}$ ($^\circ$) $\downarrow$ & $\Delta q$ ($^\circ$) $\downarrow$ & MPJPE (mm) $\downarrow$ \\
\midrule
Noisy    & 27.7 & 30.8 & 18.4 \\
NRDF-ZS & 27.0 & 30.2 & 17.9 \\
Denoised & \textbf{22.9} & \textbf{26.6} & \textbf{14.6} \\
\bottomrule
\end{tabular}
\vspace{-1.5mm}
\end{table}

\noindent \paragraph{Ablation studies}
We provide detailed ablation studies in Appendix~\cref{app:ablation} to evaluate the direction matching loss, \handmodel{} representation, reference grasp pool, and negative sampling. The proposed design consistently provides performance improvements.

\vspace{-2mm}
\section{Conclusion}
\vspace{-2mm}
We introduced \method{}, an object-aware geometric generative prior that unifies dexterous pose denoising and generation across robot hand embodiments. By representing hinge joint sets on a $J$-torus, DexNDF turns sparse interaction demonstrations into guidance for grasping, imitation learning, and model predictive control through a shared conditional distance field and our novel tempered geodesic projection algorithm. Experiments show gains across embodiments and transfer to an unseen hand without target-hand specific data. 

\paragraph{Limitations \& future work}
Our work still requires further evaluation on real robot hands with real-world RL feedback. Our next step is to incorporate the prior into world models and validate its effectiveness on real dexterous robots.

\section{LLM Usage Statement}
The core code was written by the authors, who also validated the logic of the entire codebase. We primarily used Claude Code and Codex to assist with code debugging and repetitive tasks, such as reusing existing settings to render new images. The main paper and appendix were written by the authors, with ChatGPT used for grammar correction.

\section*{Acknowledgements}
T.~Birdal was supported by a UKRI Future Leaders Fellowship
[grant number MR/Y018818/1].
The authors acknowledge support from the UK AI Research Resource
(AIRR Isambard AI) through grant 0251-4584-0945-1 -- TopoFound.

{
    \small
    \bibliographystyle{ieeenat_fullname}
    \bibliography{main}
}

\clearpage
\flushbottom
\setcounter{equation}{0}
\setcounter{figure}{0}
\setcounter{table}{0}
\setcounter{section}{0}

\renewcommand{\theequation}{S\arabic{equation}}
\renewcommand{\thefigure}{S\arabic{figure}}
\renewcommand{\thetable}{S\arabic{table}}
\renewcommand{\thesection}{S\arabic{section}}

\renewcommand{\theHsection}{supp.\arabic{section}}
\renewcommand{\theHequation}{supp.\arabic{equation}}
\renewcommand{\theHfigure}{supp.\arabic{figure}}
\renewcommand{\theHtable}{supp.\arabic{table}}

\maketitlesupplementary
\section{Discussions \& Theory}

\subsection{Advantages over Decoder-Based and Diffusion Generative Priors}
Compared to VAE-based latent priors such as HuMoR~\cite{rempe2021humor}, PiHand~\cite{berndt2026pihand} and HMP~\cite{duran2024hmp} or diffusion priors such as G-HOP~\cite{ye2024g}, \method{} offers numerous advantages for robot control, which we discuss below:
\begin{enumerate}[nosep]
    \item \textbf{Richer Loss via Distances:} NDFs assume that one can define a metric in the data space. While this is hard for images, geometric objects such as our \handmodel~easily admit such distance, for example, the Riemannian distance in the product space. Despite similarities, flow or diffusion models lack this loss, and resort purely to score matching / gradient learning. This enables us to solve similar problems with reduced number of parameters, while retaining improved accuracy.
    \item \textbf{Zero Decoder Distortion:} VAEs map a Euclidean Gaussian latent $\mathbf{z} \in \R^{d_{\mathrm{lat}}}$ through a nonlinear decoder $D(\mathbf{z})$, which warps the Riemannian metric of the joint space via the pullback metric $\mathbf{J}_D^\top \mathbf{J}_D$ and suffers from posterior collapse and out-of-distribution decoding errors. \method{} operates directly on the intrinsic manifold $\Mane = (\Sp^1)^{J_e}$ with no decoder bottleneck.
    \item \textbf{Efficient Plausibility Scoring:} In RL reward shaping and MPC rollout evaluation across a large number of parallel environments, \method{} uses a lightweight MLP to score hand configurations via a few geodesic projection steps, whereas VAEs require encoding/decoding reconstruction cycles and diffusion priors require dozens of iterative denoising steps or high-variance score distillation (SDS)~\cite{poole2023dreamfusion}.
    \item \textbf{Analytic Manifold Gradients:} Refining a pose with a VAE prior requires solving an inner optimization $\min_{\mathbf{z}} \norm{D(\mathbf{z}) - \x}^2 + \lambda \norm{\mathbf{z}}^2$ by backpropagating through the decoder Jacobian at each step. \method{} computes the exact geodesic projection direction in a single backward pass via \cref{eq:riemannian_descent}.
    \item \textbf{Cross-Embodiment Modularity:} Decoder-based priors entangle embodiment kinematics in both encoder and decoder weights. \method{} isolates embodiment-specific kinematics into a lightweight input adapter $\Adap$ while sharing the core distance field across all hands.
    
\end{enumerate}

All these make NDFs, especially our robot-hand focused \method{}, particularly strong in the applications we consider. 

\subsection{Scope of the Prior: Articulation vs Contact}
\method{} is designed to model the dexterous hand's internal articulation and, like standard articulation priors~\cite{tiwari2022pose, he2024nrdf, liu2026handf}, is invariant to the global pose. Its object conditioning therefore captures which finger configurations are plausible for a given object geometry, rather than where the hand should be positioned relative to the object. Global placement and physical contact are instead handled by the task-specific data term that is combined with the prior (\cref{sec:downstream_integration}). In RL-based imitation, this is provided by the object-tracking reward and contact gate under physics simulation. In MPC, by the tracking cost of simulated rollouts. In dexterous grasping, by the contact-based objective. These terms constrain the wrist pose and encourage physical contact, but they do not fully determine the finger configuration and can therefore admit implausible articulations. \method{} complements these objectives by resolving this remaining ambiguity. The improvements observed when adding \method{} in RL, MPC, and grasp synthesis (\cref{sec:results_main_paper}) are consistent with this complementary role.

\section{Riemannian Geometry and Proofs}
\label{app:riemannian_geometry}

In this section, we provide complete derivations and proofs for the operators and theoretical propositions presented in \cref{sec:method}, as well as the quaternion-manifold projection operators used by the $(\Sp^3)^J$ baselines (\emph{NRDF}~\cite{he2024nrdf} and \emph{HaNDF}~\cite{liu2026handf}).

\subsection{Overview of Riemannian Geometry}
\label{sec:riemann}
A smooth $d$-dimensional Riemannian manifold $(\Man, \metric)$ is a differentiable manifold $\Man$ equipped with a smoothly varying positive-definite inner product $\metric_{\x} : \Tang_{\x}\Man \times \Tang_{\x}\Man \to \R$, denoted $\ip{\uvec, \vvec}_{\x}$, on the tangent space $\Tang_{\x}\Man$ at each point $\x \in \Man$~\cite{boumal2023introduction}. The induced norm $\norm{\vvec}_{\x} = \sqrt{\ip{\vvec, \vvec}_{\x}}$ defines the length of a smooth curve $\gamma : [0,1] \to \Man$, and the geodesic distance $\distM(\x, \xprime)$ is the infimum of curve lengths connecting $\x$ and $\xprime$. The Riemannian exponential map $\Exp_{\x} : \Tang_{\x}\Man \to \Man$ maps a tangent vector $\vvec \in \Tang_{\x}\Man$ to the point reached at unit time along the unique constant-speed geodesic starting at $\x$ with initial velocity $\vvec$. Its local inverse (within the injectivity radius) is the logarithmic map $\Log_{\x} : \Man \to \Tang_{\x}\Man$, satisfying
\begin{equation}
    \distM(\x, \xprime) = \norm{\Log_{\x}(\xprime)}_{\x}.
    \label{eq:riem_log_dist}
\end{equation}
When $\Man$ is embedded as a Riemannian submanifold of an ambient flat space $\R^m$, the intrinsic Riemannian gradient $\rgrad f(\x) \in \Tang_{\x}\Man$ of a smooth function $f : \Man \to \R$ is obtained via the orthogonal tangent-space projection operator $\Proj_{\x} : \R^m \to \Tang_{\x}\Man$ (often termed \texttt{egrad2rgrad}~\cite{he2024nrdf,boumal2023introduction}) applied to the ambient Euclidean gradient $\egrad f(\x)$:
\begin{equation}
    \rgrad f(\x) = \Proj_{\x}\!\left(\egrad f(\x)\right).
    \label{eq:egrad2rgrad_general}
\end{equation}

\subsection{Quaternion Baseline Projection on the Sphere}
For the quaternion-based baselines (\emph{NRDF}~\cite{he2024nrdf} and \emph{HaNDF}~\cite{liu2026handf}), each joint $j \in \{1, \dots, J\}$ is represented as a unit quaternion $\q_j \in \Sp^3 \subset \R^4$. Given an ambient gradient $\gvec_j = \egrad_{\q_j} f_\Phi(\q) \in \R^4$, the orthogonal projection onto
\begin{equation}
    \Tang_{\q_j}\Sp^3 = \Proj_{\q_j}(\gvec_j) = (\Imat_4 - \q_j \q_j^\top)\gvec_j,
\end{equation}
and the exponential map on $\Sp^3$ updates each quaternion via
\begin{equation}
    \Exp_{\q_j}(\vj) = \cos(\norm{\vj}_2)\q_j + \sin(\norm{\vj}_2)\frac{\vj}{\norm{\vj}_2}.
\end{equation}
After iterative projection on $(\Sp^3)^J$, the resulting quaternions are projected back onto the mechanical hinge axes $\kvec_j$ to extract scalar joint angles $\theta_j$.

\subsection{On the Operators of the Revolute Torus}
We now provide more details on the geometry of our manifold consisting of hinge joints. 
Each factor 
\begin{equation}
\Sp^1 = \{\xj \in \R^2 \mid \xj^\top \xj = 1\}
\end{equation}
is a 1-dimensional embedded Riemannian submanifold of $\R^2$. Differentiating the constraint $\xj(t)^\top \xj(t) = 1$ along any smooth curve $\xj(t) \in \Sp^1$ with $\xj(0) = \xj$ and $\dot{\x}_j(0) = \vj$ yields $\xj^\top \vj = 0$, establishing
\begin{equation}
    \Tang_{\xj}\Sp^1 = \{\vj \in \R^2 \mid \xj^\top \vj = 0\}.
\end{equation}
Since $\Jmat = \begin{bsmallmatrix} 0 & -1 \\ 1 & 0 \end{bsmallmatrix}$ is skew-symmetric ($\Jmat^\top = -\Jmat$) and orthogonal ($\Jmat^\top \Jmat = \Imat_2$), the vector 
\begin{equation}
\tvec(\xj) = \Jmat\xj = [-\sin\theta_j, \cos\theta_j]^\top
\end{equation}
satisfies 
\begin{equation}
\xj^\top \tvec(\xj) = \xj^\top \Jmat \xj = 0
\end{equation}
and $\norm{\tvec(\xj)}_2 = \norm{\xj}_2 = 1$, forming a global orthonormal basis of $\Tang_{\xj}\Sp^1$.

For any ambient gradient vector $\gj \in \R^2$, orthogonal projection onto $\Tang_{\xj}\Sp^1$ removes the normal component $(\xj^\top \gj)\xj$:
\begin{equation}
\begin{split}
    \Proj_{\xj}(\gj) &= \gj - (\xj^\top \gj)\xj \\
    &= \left(\Imat_2 - \xj\xj^\top\right)\gj = \left(\tvec(\xj)^\top \gj\right)\tvec(\xj),
\end{split}
\label{eq:supp_proj_proof}
\end{equation}
since $\{\xj, \tvec(\xj)\}$ is an orthonormal basis of $\R^2$ ($\xj\xj^\top + \tvec(\xj)\tvec(\xj)^\top = \Imat_2$).

Constant-speed geodesics on $\Sp^1$ starting at $\xj$ with initial tangent velocity
\begin{equation}
\vj = \omega_j \tvec(\xj) \in \Tang_{\xj}\Sp^1   
\end{equation}
are great-circle arcs 
\begin{align}
\gamma_j(t) &= [\cos(\theta_j + t\omega_j), \sin(\theta_j + t\omega_j)]^\top \\
&= \cos(t\omega_j)\xj + \sin(t\omega_j)\tvec(\xj).
\end{align}
Evaluating at $t=1$ gives the exponential map in \cref{eq:exp_map_s1}. Setting $\gamma_j(1) = \xjprime$ and taking inner products with $\xj$ and $\tvec(\xj)$ yields $\cos\omega_j = \xj^\top \xjprime$ and $\sin\omega_j = \tvec(\xj)^\top \xjprime$, so
\begin{equation}
 \omega_j = \operatorname{atan2}(\tvec(\xj)^\top \xjprime, \xj^\top \xjprime) \in (-\pi, \pi)   
\end{equation}
for $\xjprime \neq -\xj$, yielding \cref{eq:log_map_s1} and the geodesic distance.

\subsection{On the Elimination of Off-axis Drift}
\label{app:off_axis_drift}
Under the quaternion double cover $\Sp^3 \to \SO(3)$, a 1-DoF revolute joint rotating about a fixed unit axis $\kvec_j \in \Sp^2$ traces the 1-dimensional great-circle subgroup $\mathcal{H}_{\kvec_j} = \{\q_j(\theta_j) = [\cos(\theta_j/2), \sin(\theta_j/2)\kvec_j^\top]^\top\} \subset \Sp^3$. The tangent space $\Tang_{\q_j}\Sp^3 = \{\mathbf{u} \in \R^4 \mid \q_j^\top \mathbf{u} = 0\}$ is 3-dimensional, whereas the mechanically admissible tangent subspace 
\begin{equation}
    \Tang_{\q_j}\mathcal{H}_{\kvec_j} = \mathrm{span}\{[-\frac{1}{2}\sin(\theta_j/2), \frac{1}{2}\cos(\theta_j/2)\kvec_j^\top]^\top\}\nonumber
\end{equation}
is 1-dimensional. Its orthogonal complement in $\Tang_{\q_j}\Sp^3$ is the 2-dimensional normal bundle $\mathcal{N}_{\q_j}\mathcal{H}_{\kvec_j}$
corresponding to rotations around axes orthogonal to $\kvec_j$. 
For a learned neural field $f_\Phi : (\Sp^3)^J \to \Rp$ with non-zero approximation error $\varepsilon_{\perp} = \norm{\Proj_{\mathcal{N}}\egrad_{\q} f_\Phi}_2 > 0$ in the $2J$-dimensional normal bundle $\mathcal{N}$, a $K$-step Riemannian gradient descent on $(\Sp^3)^J$ accumulates off-axis mechanical constraint violation scaling as $\mathcal{O}(K \eta \varepsilon_{\perp})$, requiring post-hoc axis projection that invalidates geodesic optimality: Riemannian gradient updates on $(\Sp^3)^J$ step along $\Tang_{\q_j}\Sp^3$ out of $\mathcal{H}_{\kvec_j}$, accumulating off-axis drift of order $\mathcal{O}(K \eta \varepsilon_\perp)$ over $K$ steps. On $\Man = (\Sp^1)^J$, the manifold itself coincides with $\prod_{j=1}^J \mathcal{H}_{\kvec_j}$, so 
\begin{equation}
    \mathcal{N}_{\xj}\Sp^1 \cap \Tang_{\xj}\Sp^1 = \{\mathbf{0}\}
\end{equation}
and off-axis drift is identically zero.

\subsection{Proof of Proposition 1 (Eikonal Score)}
\label{app:proof}
\begin{proof}
Let $\distMe(\x, \ZeroSet_e(\Obj)) = \min_{\xprime \in \ZeroSet_e(\Obj)} \distMe(\x, \xprime)$ and $\Mane = (\Sp^1)^{J_e}$ a complete, compact Riemannian manifold with cut locus: 
\begin{equation}
    \x \in \Mane \setminus (\ZeroSet_e(\Obj) \cup \mathrm{Cut}(\ZeroSet_e(\Obj))).
\end{equation}
Since $\ZeroSet_e(\Obj)$ is closed, for any 
\begin{equation}
    \x \notin \ZeroSet_e(\Obj) \cup \mathrm{Cut}(\ZeroSet_e(\Obj)),
\end{equation}
there exists a unique minimizing geodesic $\gamma : [0, L] \to \Mane$ parameterized by arc length ($L = \distMe(\x, \xstar)$) from $\xstar \in \ZeroSet_e(\Obj)$ to $\x$. By the first variation of arc length (Gauss's Lemma~\cite{boumal2023introduction}), the Riemannian gradient of the distance function satisfies
\begin{equation}
    \rgrad_{\x}\distMe(\x, \ZeroSet_e(\Obj)) = \dot{\gamma}(L) = -\frac{\Log_{\x}(\xstar)}{\norm{\Log_{\x}(\xstar)}_{\x}},
\end{equation}
which has unit norm $\norm{\rgrad_{\x}\fndf}_{\x} = 1$. Differentiating
\begin{equation}
\log p_\beta(\x \mid \Obj, e) = -\beta \fndf(\x \mid \Obj, e) - \log \PartFn(\beta, \Obj, e)\nonumber
\end{equation}
immediately yields \cref{eq:eikonal_score}.
\end{proof}

Note that $\left(\Sp^1\right)^J$ is locally isometric to $\R^J$ under the product Riemannian metric. For any $\vvec \in \Tang_{\x_0} \Man$ with $\left\|\vvec_j\right\|_2=\left|\omega_j\right|<\pi$ for all $j$, the exponential map $\x=\Exp_{\x_0}(\vvec)$ yields a unique minimizing geodesic, with length
\begin{equation}
    d_{\mathcal{M}}\left(\x_0, \x\right)=\sqrt{\sum_{j=1}^J\left\|\vvec_j\right\|_2^2}=\|\vvec\|_{\x_0} .
\end{equation}

\subsection{Metric-awareness, Locality, and Diversity}
\label{app:metric}
Our method naturally reconciles \emph{locality} (needed for demonstration tracking and denoising) with \emph{diversity} (for multi-modal grasp synthesis). Specifically, the zero-level set $\ZeroSet_e(\Obj) = \bigcup_{m=1}^M \mathcal{C}_m$ decomposes into distinct functional grasp modes $\mathcal{C}_m$ (e.g., power grasps, pinch grasps, top-down vs.\ side approaches). The cut locus $\mathrm{Cut}(\ZeroSet_e(\Obj))$ partitions the torus $\Mane$ into \emph{metric Voronoi basins of attraction}:
\begin{equation}
    \mathcal{V}_m = \{\x \in \Mane \mid \argmin_{\xprime \in \ZeroSet_e(\Obj)} \distMe(\x, \xprime) \in \mathcal{C}_m\}.
\end{equation}
When refining a noisy motion (or a retargeted demonstration $\x^{(0)} \in \mathcal{V}_m$), geodesic projection (\cref{eq:riemannian_descent}) follows the shortest path within $\mathcal{V}_m$, strictly preserving the human's local grasp intent without mode-jumping (\emph{locality}). Conversely, when initializing $\x^{(0)}$ from the uniform Haar measure on $(\Sp^1)^{J_e}$ or exploring via Riemannian Langevin dynamics (\cref{eq:riemannian_langevin}), trajectories populate multiple Voronoi cells $\{\mathcal{V}_m\}_{m=1}^M$ in proportion to their geodesic basin volumes, yielding high mode coverage (\emph{diversity}).

\subsection{On Sampling and Rejection}
Our theoretical analysis characterizes exact distance fields under the product $\ell_2$ Riemannian metric, while training uses empirical distance targets derived from pooled reference configurations. For any differentiable learned field, the induced Gibbs model satisfies $\rgrad\log p_\beta=-\beta\,\rgrad f_\Phi$; consequently, $\Loss_{\mathrm{dir}}$ performs score direction matching by aligning the model’s score direction with the logarithmic-map direction toward the selected reference. This provides geometric directional supervision without assuming that the empirical reference is the true nearest feasible configuration, enforcing score magnitude, or identifying the score with that of the data distribution. ATGP uses this learned direction in a distance-adaptive stochastic projection procedure, with $\beta$ controlling exploration and a deterministic projection update recovered as $\beta\to\infty$. The Gibbs formulation motivates this construction, but we do not claim that ATGP preserves or exactly samples the associated Gibbs distribution.

Note that, stochastic algorithms, assuming the gradient noise to be Gaussian distributed can eliminate the costly rejection steps in MCMC-type algorithms~\cite{liu2016stochastic,birdal2018bayesian}. Inspired by this our projection is also free of the rejection. Also note that our adaptive optimizer uses the predicted distance as the step size. While optimization drives $f_\Phi$ towards $0$, finite $\beta$ avoids vanishing gradients and thus for small enough $\eta$, ATGP acts as an (approximate) sampler: more crude away from the zero level-set and around the local mode near the zero level-set.

\section{Implementation and Applications}
\label{app:implementation_and_applications}

\subsection{Network Architecture and Training}

For each robotic hand embodiment $e \in \{\text{Inspire}, \text{Allegro}, \text{XHand}, \text{Shadow}\}$, the joint configuration $\thetab \in [-\pi, \pi)^{J_e}$ is embedded into $\x \in (\Sp^1)^{J_e} \subset \R^{2J_e}$ via \cref{eq:hinge_joint}. The embodiment-specific adapter $\Adap : \R^{2J_e} \to \R^{512}$ consists of 2 fully connected layers with hidden dimension $512$ and a GELU activation. The 64-dimensional DeepSDF~\cite{park2019deepsdf} object shape code $\zO \in \R^{64}$ is projected via $\Wmat \in \R^{512 \times 64}$ and added to $\hfeat = \Adap(\x)$. The shared distance predictor $\Pred : \R^{512} \to \Rp$ comprises 6 fully connected layers (widths $1024$, $1024$, $1024$, $256$, $64$, $1$) with GELU activations and a final non-negative activation to guarantee $\fndf(\x \mid \Obj, e) \geq 0$. We train \method{} using AdamW with learning rate $10^{-4}$ and batch size $1{,}024$.

\subsection{Cross-embodiment Alignment}
\label{app:alignment_target_retrieval}
Let $d=\ogdnn(\boldsymbol{\theta},O)$
denote the query's distance label. For each retrieved
object $O'$, we identify the five feature-bank entries
from other embodiments whose distance labels are closest
to $d$. We uniformly sample one of these entries and use
its cached feature as the target $\mathbf{t}_{O'}$.
Each distance label is computed using the reference
grasp pool of its corresponding embodiment.

\subsection{Geometry-guided Negative Sampling}
\label{app:geometry_sampling}

We construct candidate negative configurations through
configuration recombination and cross-embodiment
retargeting. Both procedures use the object distance
$\dobj(\Obj, \Objp) = \norm{\zO - \zOp}_2$ to select donor grasps
from outside the query object's geometry neighbourhoods.

\paragraph{Configuration recombination}
For both whole-hand and per-finger recombination,
donor grasps are sampled from training objects outside
$\{O\}\cup\mathcal{N}_K(O)$.
This exclusion uses the same object neighbourhood
as the reference grasp pool $\mathcal{P}_K(O)$.
We use $K=15$ for Inspire, $K=7$ for Allegro and
XHand, and $K=2$ for Shadow.

\paragraph{Cross-embodiment retargeting}
Cross-embodiment samples account for 40\% of the
training samples. We first identify the query object's
100 nearest neighbours in geometry embedding space,
searching over the object collection of all four
embodiments. We then sample grasps from other embodiments
on objects outside this neighbourhood, also excluding
the query object itself. These grasps are retargeted
to the current hand through fingertip matching.
The 100-object exclusion size is independent of
the reference-pool size $K$ and the alignment
retrieval size $K_a=30$.

\paragraph{Distance supervision}
For each generated configuration, we compute its
$\ogdnn$ label against the query object's
reference grasp pool for the target embodiment.
These continuous distance labels are used directly
for field supervision. Configurations with positive
labels provide negative supervision, while configurations
with zero distance retain zero labels.
Thus, donor selection does not impose a fixed
negative label on the generated configurations.

\subsection{Downstream Task Formulations}
\label{sec:downstream_integration}

Once trained, \method{} remains frozen and acts as a plug-and-play geometric prior across downstream tasks. Note that we use six training embodiments in total: the shared cross-embodiment field is trained on four hands (Inspire, Allegro, XHand, Shadow) and used for denoising, generation, RL-based imitation and MPC, while the grasping experiments (\cref{tab:dro_handf}) use the HRDexDB hand versions (Allegro~v5, Inspire~F1), for which we train a second field with the identical architecture and losses on these two embodiments. The Sharpa hand is used only as an unseen test embodiment and is never seen during training.

\paragraph{1. RL-Based imitation learning}
In physics-based residual RL for human-to-robot imitation (building upon ManipTrans~\cite{li2025maniptrans}), a policy learns residual joint actions $\Delta \thetab_t$ on top of a base trajectory imitator tracking a retargeted human demonstration. We integrate \method{} in two ways:
\begin{itemize}
    \item \textbf{Contact-Gated Plausibility Reward (\method{}-S):} We augment the task reward $\rew_t^{\mathrm{task}}$ at rollout step $t$ with an exponential manifold proximity bonus:
    \begin{equation}
        \rew_t = \rew_t^{\mathrm{task}} + w\,\gate_t \exp\!\left(-k\,\fndf(\xt \mid \Obj, e)\right),
        \label{eq:handf_reward}
    \end{equation}
    where $\xt \in \Mane$ is the simulated robot hand configuration, $w > 0$ and $k > 0$ are reward scale and sharpness parameters, and $\gate_t \in [0, 1]$ is a demonstration-driven fingertip proximity gate that activates the prior only during object interaction phases (preventing premature finger closure during free-space reach):
    \begin{equation}
        \gate_t = \clip\!\left(\frac{d_{\mathrm{hi}} - \min_{i} d_i^{\mathrm{demo}}(t)}{d_{\mathrm{hi}} - d_{\mathrm{lo}}},\; 0,\; 1\right),
        \label{eq:handf_gate}
    \end{equation}
    where $d_i^{\mathrm{demo}}(t)$ is the Euclidean distance from human fingertip $i$ to the object surface at frame $t$, with $d_{\mathrm{lo}} = 2\,\mathrm{cm}$ and $d_{\mathrm{hi}} = 3\,\mathrm{cm}$.
    \item \textbf{Projection-based reward (DexNDF).} We apply iterative geodesic projection (\cref{eq:riemannian_descent}) to the current simulated hand configuration $x^t$ and use the distance to its projection $x^{t+T}$ to compute the reward in~\cref{eq:rl_reward_dexndf}.

\end{itemize}

\paragraph{2. Sampling-based Model Predictive Control (MPC)}
In sampling-based trajectory optimization such as SPIDER~\cite{pan2025spider}, at each replanning step $t$, $N_{\mathrm{mpc}}$ noisy candidate action trajectories $\{\thetab_{t:t+H}^{(n)}\}_{n=1}^{N_{\mathrm{mpc}}}$ are sampled and rolled out in parallel physics simulations (MuJoCo). Standard isotropic noise wastes samples on unnatural finger configurations. 
We augment the MPC rollout trajectory cost $J_{\mathrm{mpc}}$
with a cumulative penalty on DexNDF projection displacements:
\begin{align}
J_{\mathrm{total}}\!\left(\x_{t:t+H}^{(n)}\right)
&= J_{\mathrm{mpc}}\!\left(\x_{t:t+H}^{(n)}\right) \\
&\quad + \alpha_{\mathrm{mpc}} \sum_{\tau=t}^{t+H}
d_{\mathcal{M}_e}\!\left(\x_{\tau}^{(n)}, \hat{\x}_{\tau}^{(n)}\right),
\label{eq:mpc_cost}
\end{align}
where \(\hat{\x}_{\tau}^{(n)}\) is the projection of the simulated hand
configuration \(\x_{\tau}^{(n)}\), computed iteratively using Eq.~(13)
conditioned on \(\Obj\) and \(e\). The weight \(\alpha_{\mathrm{mpc}}>0\)
controls the penalty for larger projection displacements.

\paragraph{3. Test-time dexterous grasp synthesis}
Given an optimization-based or generative grasp synthesizer such as DRO-Grasp~\cite{wei2025mathcal} or CEDex~\cite{wu2026cedex} that outputs candidate robot grasps $\x^{(0)} \in \Mane$ for a target object $\Obj$, we refine the synthesized finger configurations via Riemannian gradient descent on the combined objective:
\begin{equation}
    \min_{\x \in \Mane} \; \Loss_{\mathrm{grasp}}(\x, \Obj) + \mu_{\mathrm{grasp}}\,\fndf(\x \mid \Obj, e),
    \label{eq:grasp_refinement}
\end{equation}
using the exponential map update in \cref{eq:riemannian_descent} to snap candidate grasps onto the zero-level set $\ZeroSet_e(\Obj)$ while maintaining contact consistency.

\paragraph{4. Generalization to unseen hand embodiments}
When deploying on a novel robotic hand $e_{\mathrm{new}} \notin \EmbodSet$ (such as the $J_{e_{\mathrm{new}}}$-DoF Sharpa hand) not seen during pretraining, the shared distance predictor $\Pred$ and object projection $\Wmat$ in \cref{eq:shared_field} remain fixed, while a lightweight adapter $A_{e_{\mathrm{new}}} : (\Sp^1)^{J_{e_{\mathrm{new}}}} \to \R^D$ maps the new hand's torus configuration into the aligned latent space $\R^D$, enabling geodesic denoising via \cref{eq:riemannian_descent}.

\subsection{Adaptive Tempered Geodesic Projection}
\label{sec:atgp_alg}
We summarize ATGP (\cref{eq:riemannian_langevin} and~\cref{eq:riemannian_descent} of the main paper) in~\cref{alg:atgp}. ATGP uses the learned distance-field gradient to perform distance-adaptive geodesic updates, while the inverse temperature $\beta$ controls the magnitude of stochastic exploration. As $\beta \rightarrow \infty$, the stochastic term vanishes and ATGP reduces to deterministic geodesic projection. For finite $\beta$, ATGP provides stochastic exploration around plausible modes. It is motivated by the tempered Gibbs formulation, but is not intended to exactly sample the corresponding Gibbs distribution.

\begin{algorithm*}[!tbp]
\caption{Adaptive Tempered Geodesic Projection (ATGP).}
\label{alg:atgp}
\begin{algorithmic}[1]
\Require initial configuration $\mathbf{x}^0 \in \mathcal{M}_e$ (initial pose for denoising or generation); object code $\mathbf{z}_\mathcal{O}$; embodiment $e$; inverse temperature $\beta$ ($\beta \to \infty$ gives deterministic projection); step-size schedule $\{\eta_t\}_{t=0}^{T-1}$; number of steps $T$; joint limits $[\theta^{\min}_j,\,\theta^{\max}_j]$
\Ensure projected configuration $\mathbf{x}^T$

\For{$t = 0, \dots, T-1$}
    \State $f^t \gets f_\Phi(\mathbf{x}^t \mid \mathcal{O},e)$
    \State Sample $\boldsymbol{\xi}^t \sim \mathcal{N}(\mathbf{0},\mathbf{I}_{2J_e})$
    \State $\mathbf{g}_\beta^t \gets
    \Pi_{\mathbf{x}^t}\!\left(
    \nabla_{\mathbf{x}} f_\Phi(\mathbf{x}^t \mid \mathcal{O},e)
    + \sqrt{\frac{2}{\beta}}\,\boldsymbol{\xi}^t
    \right)$
    \Comment{\cref{eq:riemannian_langevin}}

    \For{$j = 1, \dots, J_e$} \Comment{in parallel over joints}
        \State $\mathbf{u}_j \gets
        [-x^t_{j,2},\;x^t_{j,1}]^\top$
        \Comment{unit tangent at $\mathbf{x}^t_j$}

        \State $\omega_j \gets
        -\eta_t f^t\,\mathbf{u}_j^\top
        \mathbf{g}_{\beta,j}^t$

        \State $\mathbf{x}^{t+1}_j \gets
        \cos(\omega_j)\mathbf{x}^t_j
        + \sin(\omega_j)\mathbf{u}_j$
        \Comment{\cref{eq:riemannian_descent}}

        \State $\theta_j \gets
        \operatorname{clip}\!\left(
        \operatorname{atan2}(x^{t+1}_{j,2},\,x^{t+1}_{j,1}),
        \theta^{\min}_j,\,
        \theta^{\max}_j
        \right)$

        \State $\mathbf{x}^{t+1}_j \gets
        [\cos\theta_j,\;\sin\theta_j]^\top$
        \Comment{joint limits}
    \EndFor
\EndFor

\State \Return $\mathbf{x}^T$, with joint angles
$\theta_j = \operatorname{atan2}(x^T_{j,2},\,x^T_{j,1})$
\end{algorithmic}
\end{algorithm*}

\subsection{Datasets and Evaluation Protocol}
\paragraph{Datasets}
We train a single field on grasp poses from four robot hands: Inspire (12 joints), Allegro (16), XHand (12), and Shadow (22).
For the dexterous grasping experiments, we train a separate field for Inspire F1 and Allegro v5.
For Inspire, we use grasps from DexManipNet~\cite{li2025maniptrans} and the Inspire trajectories released with SPIDER~\cite{pan2025spider}.
Allegro and XHand grasps come from the SPIDER trajectories, while Shadow grasps come from the filtered CMapDataset provided by DRO-Grasp~\cite{wei2025mathcal}.
For each trajectory, we retain frames in which at least two fingers are within 6\,mm of the object surface, subsample these frames to approximately 12\,Hz, and keep at most 300 poses per object.
The objects come from OakInk~\cite{yang2022oakink}, OakInk2~\cite{zhan2024oakink2}, HRDexDB~\cite{lim2026hrdexdb}, DexYCB~\cite{chao2021dexycb}, HOT3D~\cite{banerjee2025hot3d}, and the CMapDataset.
We split the data by object: any object held out for one hand is excluded from the training data for all hands.
The training set contains 269k grasps from 1{,}090 objects for Inspire, 12.6k grasps from 148 objects for Allegro, 11.7k grasps from 148 objects for XHand, and 3.1k grasps from 45 objects for Shadow.
The held-out set contains 167 objects across the four hands.

\paragraph{Pose denoising}
For each hand, we sample 1{,}000 held-out grasps and perturb each grasp along a random direction in joint space.
We vary the per-joint RMS noise magnitude from $20^\circ$ to $80^\circ$ in increments of $10^\circ$ and clip the perturbed joint angles to their limits.
We report three metrics: $\Delta q$ (joint-angle error relative to the clean grasp), $d_{\mathrm{NN}}$ (joint-angle distance to the nearest real grasp of the same object), and MPJPE (mean distance between corresponding link origins in the wrist frame).

\paragraph{Pose generation}
For each test object, we generate 20 poses, with around 3K poses in total over the four hands.
We report $d_{\mathrm{NN}}$ as defined above, APD (average pairwise distance between poses generated for the same object, measured using link origins), and FID (Fr\'echet distance between the distributions of link origins for generated poses and held-out grasps).

\subsection{Baseline Implementation}

\paragraph{NRDF~\cite{he2024nrdf} and HaNDF~\cite{liu2026handf}}
Both methods are defined on ball joints as their official settings, so each hinge joint is represented by the unit quaternion of its rotation about the joint axis and mapped back after projection.
We train one model per hand with the original recipe using the same number of training samples as our method. NRDF has no object input, and HaNDF receives the object code as \method{} (we keep their object codes the same to keep fair comparisons). 
Following the official settings, NRDF uses $T = 200$ projection steps, while HaNDF uses $T = 500$.

\paragraph{HMP~\cite{duran2024hmp}}
We adapt the HMP setting to dexterous hands: each dexterous grasp is repeated for 16 frames and the middle frame is read out, and we train one model per hand.
For denoising, the noisy pose is encoded and decoded, with the latent code drawn from the Gaussian that the encoder outputs. For generation, the latent code is drawn from $\mathcal{N}(\mathbf{0}, \mathbf{I})$ and decoded.

\paragraph{G-Hop~\cite{ye2024g}}
We retrain G-Hop per hand with the released object autoencoder and a hand field computed from the forward kinematics of the robot hand.
Generation uses the wrist pose of a random held-out grasp of the same object.

\paragraph{NRDF-Zero-Shot~\cite{he2024nrdf}}
For NRDF-Zero-Shot, we train a new NRDF for the unseen hand using distance predictions from NRDF models trained on known hands.
We first sample poses of the unseen hand uniformly within the joint limits specified in its URDF.
For each known hand, we collect candidate poses from three sources: its training grasps, these grasps perturbed using the noise procedure of NRDF, and uniformly sampled random poses.
We pair an unseen-hand pose with a known-hand pose only if every pair of corresponding fingertips is within 5\,mm, with fingertip positions expressed in their respective palm frames.
For each matched pair, the known-hand NRDF predicts a distance at the known-hand pose, which serves as the training target for the unseen-hand pose.
We train the new NRDF for 5000 steps by minimising the $\ell_1$ difference between its predictions and these targets.

\FloatBarrier
\raggedbottom
\begingroup
\flushbottom
\setlength{\dblfloatsep}{8pt plus 2pt minus 2pt}
\setlength{\dbltextfloatsep}{10pt plus 2pt minus 2pt}

\section{Additional Experiments}
\label{app:addtional_experiments}

\begin{table*}[!tbp]
\centering
\caption{Paired comparisons of RL-based imitation success rates across hands. $\Delta$ denotes the gain in percentage points. Two-sided $p$-values are computed using paired sign-flip permutation tests and bootstrap resampling of paired clips.} %
\small
\setlength{\tabcolsep}{7pt}
\begin{tabular}{l cc c cc cc}
\toprule
 & \multicolumn{2}{c}{Success (\%)} & & \multicolumn{2}{c}{$p$-value} & \multicolumn{2}{c}{Bootstrap CI of $\Delta$} \\
\cmidrule(lr){2-3} \cmidrule(lr){5-6} \cmidrule(lr){7-8}
Compared to & Baseline & + DexNDF & $\Delta$ (pts) & Permutation & Bootstrap & 90\,\% & 95\,\% \\
\midrule
ManipTrans & 57.8 & 63.0 & $+5.20$ & 0.009 & 0.008 & $[+1.95,\,+8.51]$ & $[+1.35,\,+9.19]$ \\
+ AMP      & 59.5 & 63.0 & $+3.47$ & 0.040 & 0.037 & $[+0.74,\,+6.26]$ & $[+0.21,\,+6.81]$ \\
+ NRDF     & 59.9 & 63.0 & $+3.13$ & 0.059 & 0.054 & $[+0.45,\,+5.88]$ & $[-0.05,\,+6.40]$ \\
\bottomrule
\label{tab:rl_robustness}
\end{tabular}
\end{table*}

\begin{table*}[!tbp]
\centering
\caption{Paired comparisons of MPC success rates across hands. $\Delta$ denotes the gain in percentage points. Two-sided $p$-values are computed using exact McNemar tests on discordant clips and paired clip bootstrap resampling.} %
\small
\setlength{\tabcolsep}{7pt}
\begin{tabular}{l cc c cc cc}
\toprule
 & \multicolumn{2}{c}{Success (\%)} & & \multicolumn{2}{c}{$p$-value} & \multicolumn{2}{c}{Bootstrap CI of $\Delta$} \\
\cmidrule(lr){2-3} \cmidrule(lr){5-6} \cmidrule(lr){7-8}
Compared to & Baseline & + DexNDF & $\Delta$ (pts) & McNemar & Bootstrap & 90\,\% & 95\,\% \\
\midrule
SPIDER  & 21.4 & 28.0 & $+6.55$ & 0.052 & 0.038 & $[+1.79,\,+11.31]$ & $[+0.60,\,+12.50]$ \\
+ NRDF  & 23.2 & 28.0 & $+4.76$ & 0.077 & 0.052 & $[+1.19,\,+8.93]$  & $[+0.00,\,+9.52]$ \\
\bottomrule
\label{tab:mdp_robustness}
\end{tabular}
\end{table*}

\begin{table*}[!tbp]
\centering
\small
\caption{Dexterous pose generation results for each hand (the mean numbers were reported in~\cref{tab:generation}).}
\setlength{\tabcolsep}{3.5pt}
\begin{tabular}{l ccc ccc ccc ccc}
\toprule
 & \multicolumn{3}{c}{Inspire} & \multicolumn{3}{c}{Allegro} & \multicolumn{3}{c}{XHand} & \multicolumn{3}{c}{Shadow} \\
\cmidrule(lr){2-4}\cmidrule(lr){5-7}\cmidrule(lr){8-10}\cmidrule(lr){11-13}
Method & $d_\mathrm{NN}\!\downarrow$ & APD$\uparrow$ & FID$\downarrow$ & $d_\mathrm{NN}\!\downarrow$ & APD$\uparrow$ & FID$\downarrow$ & $d_\mathrm{NN}\!\downarrow$ & APD$\uparrow$ & FID$\downarrow$ & $d_\mathrm{NN}\!\downarrow$ & APD$\uparrow$ & FID$\downarrow$ \\
\midrule
NRDF & 25.2 & \textbf{0.81} & 1.8 & 21.9 & \underline{2.53} & 21.8 & 31.6 & \textbf{3.06} & 20.0 & 20.0 & 1.53 & 6.1 \\
HMP & 24.5 & \underline{0.74} & \underline{0.3} & 26.3 & 2.19 & \textbf{2.5} & 23.8 & 1.67 & \underline{2.6} & 21.1 & 1.14 & \underline{1.0} \\
G-Hop & \underline{18.0} & 0.25 & 0.6 & \textbf{16.0} & 0.68 & 8.6 & 19.9 & 0.76 & 7.2 & 17.6 & 0.38 & 4.6 \\
HaNDF & 24.4 & \textbf{0.81} & 1.7 & 17.2 & 1.61 & 21.0 & 21.2 & 1.70 & 12.8 & 25.0 & \textbf{1.96} & 8.8 \\
\midrule
Ours (HaNDF-sampling) & \textbf{16.8} & 0.52 & 0.6 & 16.3 & 2.15 & 39.4 & \underline{19.6} & 1.77 & 10.9 & \underline{13.7} & 1.30 & 2.2 \\
Ours (ATGP, $\beta=130$) & 18.4 & 0.70 & \textbf{0.1} & 20.6 & \textbf{2.92} & \underline{3.4} & 22.5 & \underline{2.34} & \textbf{1.2} & 19.9 & \underline{1.85} & \textbf{0.9} \\
Ours (ATGP, $\beta=300$) & \textbf{16.8} & 0.57 & \underline{0.3} & \underline{16.2} & 2.44 & 24.6 & \textbf{19.5} & 1.89 & 6.3 & \textbf{13.6} & 1.25 & \textbf{0.9} \\
Ours (ATGP, $\beta=10K$) & \textbf{16.8} & 0.52 & 0.6 & 16.4 & 2.16 & 39.8 & 19.8 & 1.80 & 10.6 & \underline{13.7} & 1.30 & 2.3 \\
\bottomrule
\end{tabular}
\label{tab:generation_per_hand}
\end{table*}

\subsection{Efficiency versus Diffusion Priors}

We compare the efficiency of the proposed \method{} with that of a hand-object diffusion prior, using G-Hop~\cite{ye2024g} as a representative baseline. G-Hop uses diffusion to generate interaction grids for hand-object interactions. Given the vector-valued output of the diffusion model, G-Hop uses a score distillation sampling (SDS) loss~\cite{poole2023dreamfusion} to obtain a scalar prior during optimization. Although G-Hop achieves strong generation performance, as shown in~\cref{tab:generation}, its substantial computational demands, associated with its high-dimensional outputs, make it prohibitively expensive for reinforcement learning (RL) policy training. 

\begin{table}[!htbp]
\centering
\caption{Computational efficiency comparison of DexNDF and G-HOP.}
\vspace{-1.5mm}
\label{tab:prior_efficiency}
\small
\setlength{\tabcolsep}{4pt}
\begin{tabular}{@{}lccc@{}}
\toprule
Metric
& \shortstack{G-HOP\\1 SDS step}
& \shortstack{G-HOP\\10 SDS steps}
& \shortstack{\textbf{DexNDF}\\5 proj.\ steps} \\
\midrule
Params         & 196.7 M & 196.7 M & \textbf{4.06 M} \\
Time per call  & 31.5 s  & 309.5 s & \textbf{5.6 ms} \\
Poses/s      & 32.5    & 3.3     & \textbf{182,756} \\
Peak GPU mem.  & 17.0 GB & 17.1 GB & \textbf{0.08 GB} \\
\bottomrule
\end{tabular}
\vspace{-1mm}
\end{table}

As shown in~\cref{tab:prior_efficiency}, with five projection steps, \method{} takes only 5.6\,ms per call and achieves a throughput of 182{,}756 poses/s. G-Hop requires 31.5\,s and 309.5\,s per call with one and ten SDS steps, respectively. \method{} uses only 4.06\,M parameters and 0.08\,GB of peak GPU memory, compared with 196.7\,M parameters and 17.0--17.1\,GB for G-Hop. These results demonstrate the computational advantages of \method{} for RL policy training.

\subsection{Robustness for RL-based Imitation}

We assess the statistical reliability of the gains in RL-based imitation across four robotic hands. Success rates are measured over 64 evaluation episodes per clip, with comparisons paired by clip. We report two-sided $p$-values from paired sign-flip permutation tests and bootstrap resampling of clips, together with bootstrap confidence intervals for the mean success-rate difference $\Delta$. As shown in~\cref{tab:rl_robustness}, \method{} increases the mean success rate by 5.20 percentage points over ManipTrans and 3.47 percentage points over its AMP-augmented variant. Both improvements are statistically significant at the 5\% level under both tests, and their 95\% bootstrap confidence intervals exclude zero. The improvement over the NRDF-augmented variant is 3.13 percentage points ($p=0.059$ for permutation and $p=0.054$ for bootstrap).

\subsection{Robustness for Model Predictive Control}

We assess the statistical reliability of the MPC success-rate gains using paired clip outcomes across three robotic hands. As shown in~\cref{tab:mdp_robustness}, \method{} increases the success rate by 6.55 percentage points over SPIDER, with a 95\% bootstrap confidence interval of $[+0.60,\,+12.50]$ percentage points. The corresponding $p$-values are 0.052 for the exact McNemar test and 0.038 for bootstrap resampling. Relative to the NRDF-augmented variant, \method{} increases the success rate by 4.76 percentage points ($p=0.077$ for McNemar and $p=0.052$ for bootstrap). The improvement over SPIDER is statistically significant at the 5\% level under the bootstrap test, while the improvement over the NRDF-augmented variant is significant at the 10\% level under both tests.

\subsection{Robustness of Dexterous Grasping}

We assess the statistical reliability of the grasp hold-rate improvements using bootstrap resampling of paired grasps across hands.

\begin{table}[!htbp]
\centering
\caption{Paired comparison of grasp hold rates across hands. $\Delta$ denotes the gain in percentage points from adding DexNDF to each method. Confidence intervals are computed by bootstrap resampling of paired grasps.}
\vspace{-1.5mm}
\label{tab:grasp_robustness}
\small
\setlength{\tabcolsep}{3pt}
\begin{tabular*}{\columnwidth}{@{\extracolsep{\fill}}lccc@{}}
\toprule
& & \multicolumn{2}{c}{Bootstrap CI of $\Delta$} \\
\cmidrule(lr){3-4}
Compared to & $\Delta$ (pts) & 90\% & 95\% \\
\midrule
DRO-Grasp & $+5.70$ & $[+4.25,\,+7.15]$ & $[+4.00,\,+7.40]$ \\
CEDex     & $+4.20$ & $[+2.15,\,+6.25]$ & $[+1.75,\,+6.60]$ \\
\bottomrule
\end{tabular*}
\end{table}

As shown in~\cref{tab:grasp_robustness}, adding \method{} increases grasp hold rates by 5.70 and 4.20 percentage points for DRO-Grasp and CEDex, respectively. Both 95\% bootstrap confidence intervals exclude zero, supporting statistically significant improvements at the 5\% level.

\subsection{Additional Results for Robot Hand Pose Generation}
\label{app:robot_hand_pose_generation}

As mentioned in the dexterous pose generation paragraph of the main paper, we provide the per-hand generation results in~\cref{tab:generation_per_hand}. The proposed \method{} achieves the best results on most hands, and the proposed ATGP consistently provides better generation performance.

Specifically, as shown in~\cref{tab:generation_per_hand}, ATGP with $\beta=130$ achieves the lowest FID on Inspire, XHand, and Shadow and the second-lowest on Allegro. Increasing $\beta$ to 300 reduces $d_\mathrm{NN}$ across all four hands, at the cost of lower pose diversity (APD).

\subsection{Object Codes for Similar-Object Retrieval}
\label{app:similar-object-retrieval}

We visualize the distribution of latent codes using t-SNE~\cite{van2008visualizing} to qualitatively assess the learned object representations on the HOI4D~\cite{liu2022hoi4d} dataset.
As shown in Fig.~\ref{fig:objecttsne}, objects within the same category form clear clusters, and training and test objects exhibit similar distribution patterns.
For categories with greater shape variation, such as toy cars, the distribution is more dispersed, but the cluster structure remains clearly recognizable.

\begin{figure}[t]
    \centering
    \includegraphics[width=0.8\columnwidth]{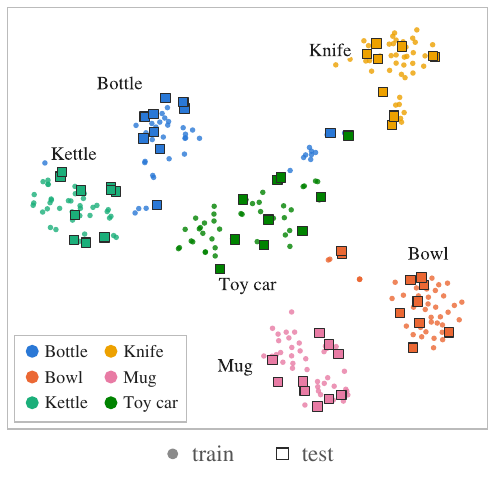}
    \vspace{-4mm}
    \caption{
        t-SNE visualization of object latent codes from the HOI4D dataset. Objects within the same category form tight clusters, suggesting similarities in their geometric representations.
    }
    \label{fig:objecttsne}
\end{figure}

\subsection{Additional Results for Zero-shot Transfer}

In addition to the dexterous hand denoising results shown in the main paper, we also provide RL-based imitation results for zero-shot transfer, where Sharpa hands show performance gains compared with the RL baseline ManipTrans~\cite{li2025maniptrans}.

\begin{table}[!htbp]
\centering
\small
\caption{Zero-shot RL imitation results on the Sharpa hand. The 95\% CI and $p$-value refer to the success-rate improvement over ManipTrans. The $p$-value comes from two-sided paired permutation test.}
\vspace{-1.5mm}
\setlength{\tabcolsep}{5pt}
\begin{tabular}{l c c c}
\toprule
Method & Success$\uparrow$ & 95\% CI & $p$-value \\
       & \scriptsize(\%)   & \scriptsize(pts) & \\
\midrule
ManipTrans           & 43.1          & --               & --    \\
+ DexNDF (zero-shot) & \textbf{49.7} & $[+0.6,\,+13.3]$ & 0.042 \\
\bottomrule
\end{tabular}
\label{tab:rl_sharpa}
\end{table}

As shown in~\cref{tab:rl_sharpa}, with \method{}, the RL imitation success rate increases from 43.1\% to 49.7\%, with a $p$-value of 0.042 and a 95\% confidence interval for the improvement that lies entirely above zero.

\subsection{ManipTrans Baseline Analysis}
\begin{table}[!htbp]
\centering
\caption{Success rate of ManipTrans configurations on objects unseen by the stage-1 imitator. Removing the stage-1 imitator and the missing-contact failure rule gives the strongest baseline, which we use in all RL experiments.}
\begin{tabular}{ccc}
\toprule
Stage-1 imitator & Missing-contact rule & Success (\%) $\uparrow$ \\
\midrule
\checkmark & \checkmark & 19.9 \\
$\times$   & \checkmark & 38.9 \\
$\times$   & $\times$   & \textbf{65.2} \\
\bottomrule
\end{tabular}
\label{tab:supp_maniptrans_baseline}
\end{table}

We evaluate several ManipTrans configurations on objects unseen by the stage-1 imitator. As shown in~\cref{tab:supp_maniptrans_baseline}, both the stage-1 imitator and the missing-contact failure rule reduce imitation performance, while removing both increases the success rate to 65.2\%. We therefore use this configuration as the baseline for all RL experiments.

\FloatBarrier
\endgroup

\section{Ablation studies}
\label{app:ablation}

\subsection{\method{} Main Ablation}
We ablate the proposed \method{} to validate the effect of the proposed unit-circle representation (see~\cref{eq:hinge_joint}) and the additional performance gain from the score direction matching loss, as shown in~\cref{tab:ablation_un_sc}.

\begin{table}[!htbp]
    \centering
    \small
    \setlength{\tabcolsep}{4pt}
    \caption{Ablation study of \method{}. We evaluate the contributions
    of the unit-circle representation (by changing it to quaternion), and score direction matching loss. The results are reported on 4 hands with mean number.}
    \label{tab:ablation_un_sc}
    \begin{tabularx}{\columnwidth}{>{\raggedright\arraybackslash}X ccc}
        \toprule
        Variant & $d_{\mathrm{NN}}$ $\downarrow$ & $\Delta q$ $\downarrow$ & MPJPE $\downarrow$ \\
                & ($^\circ$) & ($^\circ$) & (mm) \\
        \midrule
        w/o unit-circle representation           & 16.2   & 21.9   & 14.1   \\
        w/o score direction matching loss        & 16.7 & 22.6 & 14.5 \\
        \method{} (full)                         & \textbf{15.3} & \textbf{21.4} & \textbf{13.7} \\
        \bottomrule
    \end{tabularx}
\end{table}

Removing the unit-circle representation reduces model performance, increasing $d_{\mathrm{NN}}$ from $15.3^\circ$ to $16.2^\circ$, $\Delta q$ from $21.4^\circ$ to $21.9^\circ$, and MPJPE from 13.7\,mm to 14.1\,mm. However, this drop is smaller than the performance gap between \method{} and HaNDF~\cite{liu2026handf} or NRDF~\cite{he2024nrdf} (as shown in~\cref{tab:denoising}), indicating that the other components of \method{} also contribute to its overall performance.

\begin{table*}[!tbp]
  \centering
  \small
  \setlength{\tabcolsep}{4pt}

  \caption{Ablation study of the object-geometry-based distance $\xstar\in \Pool_K(\Obj)$. We ablate the reference grasp pool and geometry-guided negative sampling on categories containing at least ten objects. The last two columns report object-level discrimination win rates for within-category and cross-category comparisons.}
  \begin{tabular}{cc ccc cc cc}
    \toprule
     & & \multicolumn{3}{c}{Generation} & \multicolumn{2}{c}{Denoising} & \multicolumn{2}{c}{Object discrimination (win rate $\uparrow$)} \\
    \cmidrule(lr){3-5}\cmidrule(lr){6-7}\cmidrule(lr){8-9}
    \shortstack{Reference\\grasp pool} & \shortstack{Negatives\\(retarget.)} & dNN$\downarrow$ & APD$\uparrow$ & FID$\downarrow$ & $\Delta q\downarrow$ & MPJPE$\downarrow$ & \shortstack{Within category} & \shortstack{Cross category}  \\
     & & \scriptsize($^\circ$) & \scriptsize(cm) & \scriptsize($10^{-3}$\,m$^2$) & \scriptsize($^\circ$) & \scriptsize(mm) & \scriptsize(\%) & \scriptsize(\%)  \\
    \midrule
    $\times$   & $\times$   & 8.7          & 0.24          & \textbf{0.52} & 21.7          & 6.6          & 53.97          & 76.05           \\
    $\times$   & \checkmark & \textbf{8.1} & 0.19          & 0.68          & 21.7          & 6.4          & 55.30          & 72.27           \\
    \checkmark & $\times$   & 8.2          & 0.41          & 0.57          & \textbf{20.8} & \textbf{6.1} & 58.03          & 80.96           \\
    \checkmark & \checkmark & \textbf{8.1} & \textbf{0.43} & \textbf{0.52} & 20.9          & \textbf{6.1} & \textbf{62.44} & \textbf{81.02}  \\
    \bottomrule
  \end{tabular}
  \label{tab:pool_ablation}
\end{table*}

We ablate the effect of the object-geometry-based distance $d_{\mathrm{NN}}^{\mathrm{Obj}}$ in~\cref{tab:pool_ablation}. We separately evaluate the effects of removing the augmented reference grasp pool (\cref{eq:og_grasp_pool}) and geometry-guided negative sampling (\cref{app:geometry_sampling}), and additionally test whether the field actually uses the object code. Here, object-level $d_{\mathrm{NN}}$ cannot reliably measure the distance to a group of valid grasps (where false negatives reduce the fidelity of the metric), particularly for categories with fewer objects. We restrict the dataset to categories containing at least ten objects to make the comparison more reliable.

As shown in~\cref{tab:pool_ablation}, removing the reference grasp pool leaves $d_{\mathrm{NN}}$ unchanged (the test set still suffers from the effect of having few objects per category), but clearly degrades APD and FID. Further removing negative sampling leads to worse $d_{\mathrm{NN}}$. For denoising, the variants with the reference grasp pool achieve the best performance.

\textbf{Object-code effect test.} We further test whether \method{} makes use of the object condition. For each held-out object, we average the predicted field value over all of its held-out grasps and compare the score under the correct object code with those under alternative object codes. We evaluate within-category and cross-category comparisons separately, with cross-category scores averaged over the objects in each alternative category. The correct object is preferred in 62.4\% of within-category comparisons and 81.0\% of cross-category comparisons. The lower within-category rate is expected because objects from the same category often have similar shape codes (\cref{fig:objecttsne}) and share plausible grasps. Removing the reference grasp pool reduces the win rates to 55.3\% and 72.3\%, respectively, showing that pooling improves object-conditioned separation.

\subsection{Form of Direction Loss}

\begin{table}[!htbp]
\centering
\small
\caption{Ablation on the form of the direction loss. Denoising results averaged over the four hands.}
\begin{tabularx}{\columnwidth}{Xccc}
\toprule
Direction loss &
$d_{\mathrm{NN}}~(^\circ)\!\downarrow$ &
$\Delta q~(^\circ)\!\downarrow$ &
MPJPE (mm)$\!\downarrow$ \\
\midrule
None & 16.7 & 22.6 & 14.5 \\
$\ell_2$ & \textbf{15.3} & \textbf{21.4} & \textbf{13.6} \\
$\ell_1$ & \textbf{15.3} & \textbf{21.4} & \textbf{13.6} \\
$(1-\cos)^2$ & 15.4 & \textbf{21.4} & 13.7 \\
$1-\cos$ & \textbf{15.3} & \textbf{21.4} & 13.7 \\
\bottomrule
\end{tabularx}
\label{tab:dir_loss}
\end{table}

The direction loss compares the predicted descent direction with the direction towards the nearest valid grasp. In Tab.~\ref{tab:dir_loss} we replace the cosine distance used in the main paper by three alternatives: the $\ell_2$ and $\ell_1$ distances between the two unit-normalised directions, and the squared cosine distance $(1-\cos)^2$. All variants are trained with the same recipe and evaluated on denoising, and we report the mean over the four hands. The four forms give almost the same results ($d_{\mathrm{NN}}$ between 15.3$^\circ$ and 15.4$^\circ$, $\Delta q$ of 21.4$^\circ$, MPJPE between 13.6 and 13.7\,mm), so the particular form of the loss has little influence. Training without any direction loss is worse on all three metrics (16.7$^\circ$ / 22.6$^\circ$ / 14.5\,mm).

\subsection{Effect of Cross-Embodiment Joint Training}

\begin{table}[!htbp]
\centering
\caption{Comparison between independently trained single-hand DexNDF fields and the jointly trained cross-embodiment field. Results are averaged over Inspire, Allegro, XHand, and Shadow. Joint training achieves slightly better denoising performance while enabling a shared cross-embodiment representation.}
\label{tab:single_vs_joint}
\small
\setlength{\tabcolsep}{5pt}
\begin{tabularx}{\columnwidth}{Xccc}
\toprule
Field & $d_{\mathrm{NN}}\downarrow$ & $\Delta q\downarrow$ & MPJPE$\downarrow$ \\
      & $(^\circ)$ & $(^\circ)$ & (mm) \\
\midrule
Four single-hand fields & 15.5 & 21.6 & 13.8 \\
Joint field (DexNDF) & \textbf{15.3} & \textbf{21.4} & \textbf{13.7} \\
\bottomrule
\end{tabularx}
\end{table}

To assess whether joint training across embodiments affects denoising quality, we compare the shared \method{} field with four independently trained single-hand fields in~\cref{tab:single_vs_joint}. The jointly trained model achieves slightly better performance on all three metrics, reducing $d_{\mathrm{NN}}$ from 15.5° to 15.3°, $\Delta q$ from 21.6° to 21.4°, and MPJPE from 13.8 mm to 13.7 mm. This indicates that sharing a field across embodiments does not compromise per-hand denoising performance and can provide a small benefit from cross-embodiment training.

\subsection{Effect of Cross-embodiment Alignment}

We retrain DexNDF with $\lambda=0$ and fit the Sharpa adapter using the same procedure described in~\cref{eq:zeroshot_adapter_loss} of the main paper. As shown in~\cref{tab:sharpa_alignment_ablation}, removing $\mathcal{L}_{\mathrm{align}}$ worsens zero-shot denoising on the unseen Sharpa hand: $d_{\mathrm{NN}}$ increases from $22.9^\circ$ to $24.1^\circ$, $\Delta q$ from $26.6^\circ$ to $27.8^\circ$, and MPJPE from $14.6$ to $15.2$\,mm. Even without alignment, DexNDF achieves a lower $d_{\mathrm{NN}}$ than NRDF-ZS ($24.1^\circ$ vs.\ $27.0^\circ$). This suggests that the shared predictor $g_\psi$ and object condition may already encourage compatible latent representations across embodiments, while $\mathcal{L}_{\mathrm{align}}$ further improves transfer.
\begin{table}[!htbp]
\centering
\small
\caption{Ablation of the alignment loss for dexterous hand denoising of the unseen Sharpa hand. Removing the alignment loss worsens performance across all evaluated metrics.}
\label{tab:sharpa_alignment_ablation}
\setlength{\tabcolsep}{3pt}
\begin{tabular*}{\columnwidth}{@{\extracolsep{\fill}}l ccc@{}}
\toprule
Method & $d_{\mathrm{NN}}\!\downarrow$ & $\Delta q\!\downarrow$ & MPJPE$\downarrow$ \\
       & \scriptsize($^\circ$) & \scriptsize($^\circ$) & \scriptsize(mm) \\
\midrule
No denoising & 27.7 & 30.8 & 18.4 \\
Ours w/o alignment loss & 24.1 & 27.8 & 15.2 \\
Ours & \textbf{22.9} & \textbf{26.6} & \textbf{14.6} \\
\bottomrule
\end{tabular*}
\end{table}

\subsection{RL Imitation Reward Ablation}

In~\cref{sec:rl_based_dex_mani}, the prior is applied to the reward through the projection defined in~\cref{eq:rl_reward_dexndf}. A simpler alternative is to use the predicted distance itself,  as~\cref{eq:handf_reward}, with the same field and equal test setting. 
Tab.~\ref{tab:rl_dq_reward} compares the two variants across the four hands using the same training and evaluation protocol as the main RL experiments in Tab.~\ref{tab:robot_hands}.

\begin{table}[!htbp]
\centering
\caption{RL imitation success rates (\%) with the projection-based reward versus the direct distance reward (\method{}-S).}
\label{tab:rl_dq_reward}
\small
\setlength{\tabcolsep}{3pt}
\begin{tabular*}{\columnwidth}{@{\extracolsep{\fill}}l ccc@{}}
\toprule
Hand & ManipTrans & +~DexNDF-S & +~DexNDF (proj) \\
\midrule
Inspire & 64.8 & 69.9          & \textbf{70.6} \\
Allegro & 59.6 & 61.3          & \textbf{65.0} \\
XHand   & 57.8 & \textbf{65.1} & 61.6 \\
Shadow  & 48.8 & 51.8          & \textbf{54.7} \\
\midrule
Mean    & 57.8 & 62.0          & \textbf{63.0} \\
\bottomrule
\end{tabular*}
\end{table}

From~\cref{tab:rl_dq_reward}, both variants improve over ManipTrans on every hand. The projection reward is better on Inspire, Allegro and Shadow, the direct reward is better on XHand, and on average the projection reward is one point higher (63.0\% against 62.0\%, with 57.8\% for ManipTrans). We show that our applied projection reward slightly outperforms the direct-reward variant.

\subsection{Ablation of the Scalar-Angle Representation}

\begin{table}[!htbp]
\centering
\small
\caption{Pose generation with \handmodel{} and scalar joint angles. The results are averaged over the four hands. $d_\mathrm{NN}$ in degrees, APD in cm, FID in $10^{-3}\,\mathrm{m}^2$.}
\label{tab:scalar_generation}
\setlength{\tabcolsep}{3pt}
\begin{tabular*}{\columnwidth}{@{\extracolsep{\fill}}l ccc ccc@{}}
\toprule
& \multicolumn{3}{c}{TorusHand (ours)} & \multicolumn{3}{c}{Scalar angle} \\
\cmidrule(lr){2-4}\cmidrule(lr){5-7}
Sampler & $d_\mathrm{NN}\!\downarrow$ & APD$\uparrow$ & FID$\downarrow$ & $d_\mathrm{NN}\!\downarrow$ & APD$\uparrow$ & FID$\downarrow$ \\
\midrule
HaNDF-sampling & \textbf{16.6} & \textbf{1.43} & \textbf{13.3} & 16.9 & 1.41 & 14.5 \\
ATGP, $\beta=130$ & \textbf{20.4} & \textbf{1.95} & \textbf{1.4} & \textbf{20.4} & \textbf{1.95} & 3.8 \\
ATGP, $\beta=300$ & \textbf{16.5} & \textbf{1.54} & \textbf{8.0} & 17.0 & 1.52 & 9.9 \\
ATGP, $\beta=10K$ & \textbf{16.7} & \textbf{1.44} & \textbf{13.3} & 17.0 & 1.43 & 14.5 \\
\bottomrule
\end{tabular*}
\end{table}
To assess the effect of using \handmodel{} for hinge joints, we train a variant of our field that instead represents each joint as a scalar angle, normalised to $[0,1]$ using its joint limits. The distance labels and direction loss are computed in these normalised coordinates, while all other training settings remain unchanged. At test time, both fields are sampled using the same update rule applied to the joint angles, with the same step size and $\beta$. The joint angles are clamped to their limits after every step for both fields. \cref{tab:scalar_generation} reports pose generation results under the four settings used in the main paper (one HaNDF-sampling and three ATGP with different $\beta$). Across all four settings, \handmodel{} achieves lower or equal $d_\mathrm{NN}$, higher or equal APD, and lower FID. The largest difference occurs for ATGP with $\beta=130$, where both fields achieve the same $d_\mathrm{NN}$ and APD, but the scalar variant has an FID of 3.8, compared with 1.4 for \handmodel{}.

\subsection{Effect of TorusHand on Baseline Methods}
\label{app:effect_of_torus_baseline}
\begin{table}[h]
\centering
\small
\caption{Comparison of NRDF and HaNDF using their original quaternion representation and TorusHand. Results are averaged over Inspire, Allegro, XHand, and Shadow. Using TorusHand improves both baselines, while DexNDF achieves the best performance across all metrics.}
\label{tab:torus_baselines_supp}
\setlength{\tabcolsep}{3pt}
\begin{tabularx}{\columnwidth}{Xlccc}
\toprule
Method & Rep. &
$d_{\mathrm{NN}}~(^\circ)\!\downarrow$ &
$\Delta q~(^\circ)\!\downarrow$ &
MPJPE$\downarrow$ (mm) \\
\midrule
NRDF   & Quaternion & 21.7 & 26.3 & 17.3 \\
NRDF   & TorusHand  & 19.4 & 24.5 & 15.4 \\
HaNDF  & Quaternion & 19.2 & 25.3 & 15.9 \\
HaNDF  & TorusHand  & 17.0 & 23.3 & 15.1 \\
DexNDF & TorusHand  & \textbf{15.3} & \textbf{21.4} & \textbf{13.7} \\
\bottomrule
\end{tabularx}
\end{table}

To separate the effect of TorusHand from the other components of DexNDF, we re-evaluate NRDF and HaNDF using the same TorusHand representation. As shown in~\cref{tab:torus_baselines_supp}, TorusHand improves both baselines, while DexNDF remains best across all denoising metrics, showing that its gains are not solely due to the joint representation.

\subsection{Ablation of Adaptive Step Scaling}

\begin{table}[h]
\centering
\small
\caption{Comparison of adaptive and fixed step-size sampling. Results are averaged over the four hands.}
\label{tab:atgp_f_ablation}
\setlength{\tabcolsep}{2.5pt}
\begin{tabularx}{\columnwidth}{Xcccccc}
\toprule
& \multicolumn{3}{c}{Adaptive step size (ours)}
& \multicolumn{3}{c}{Fixed step size} \\
\cmidrule(lr){2-4}\cmidrule(lr){5-7}
Sampler
& $d_{\mathrm{NN}}\downarrow$
& APD$\uparrow$
& FID$\downarrow$
& $d_{\mathrm{NN}}\downarrow$
& APD$\uparrow$
& FID$\downarrow$ \\
\midrule
{\footnotesize HaNDF-sampling}
& \textbf{16.6} & 1.43 & \textbf{13.3}
& 16.9 & 1.43 & 13.8 \\

ATGP, $\beta=130$
& 20.4 & \textbf{1.95} & \textbf{1.4}
& \textbf{17.3} & 1.59 & 9.1 \\

ATGP, $\beta=300$
& \textbf{16.5} & \textbf{1.54} & \textbf{8.0}
& 17.0 & 1.51 & 11.9 \\

{\footnotesize ATGP, $\beta=10K$}
& \textbf{16.7} & 1.44 & \textbf{13.3}
& 16.9 & \textbf{1.46} & 13.8 \\
\bottomrule
\end{tabularx}
\end{table}

ATGP adaptively scales each update by the predicted distance $f$, so the effective step size decreases as the pose approaches the learned grasp manifold. We compare this design with a fixed-step variant that removes this distance-dependent scaling. We use $T=100$ for the adaptive variant and $T=500$ for the fixed-step variant, as the latter benefits from more projection steps. As shown in Tab.~\ref{tab:atgp_f_ablation}, adaptive scaling provides a better fidelity-diversity trade-off, particularly in the stochastic regime.

\FloatBarrier

\onecolumn
\section{More Qualitative Results}
\label{app:more_qualitative_results}

\begin{figure}[H]
    \centering
    \includegraphics[width=\textwidth]{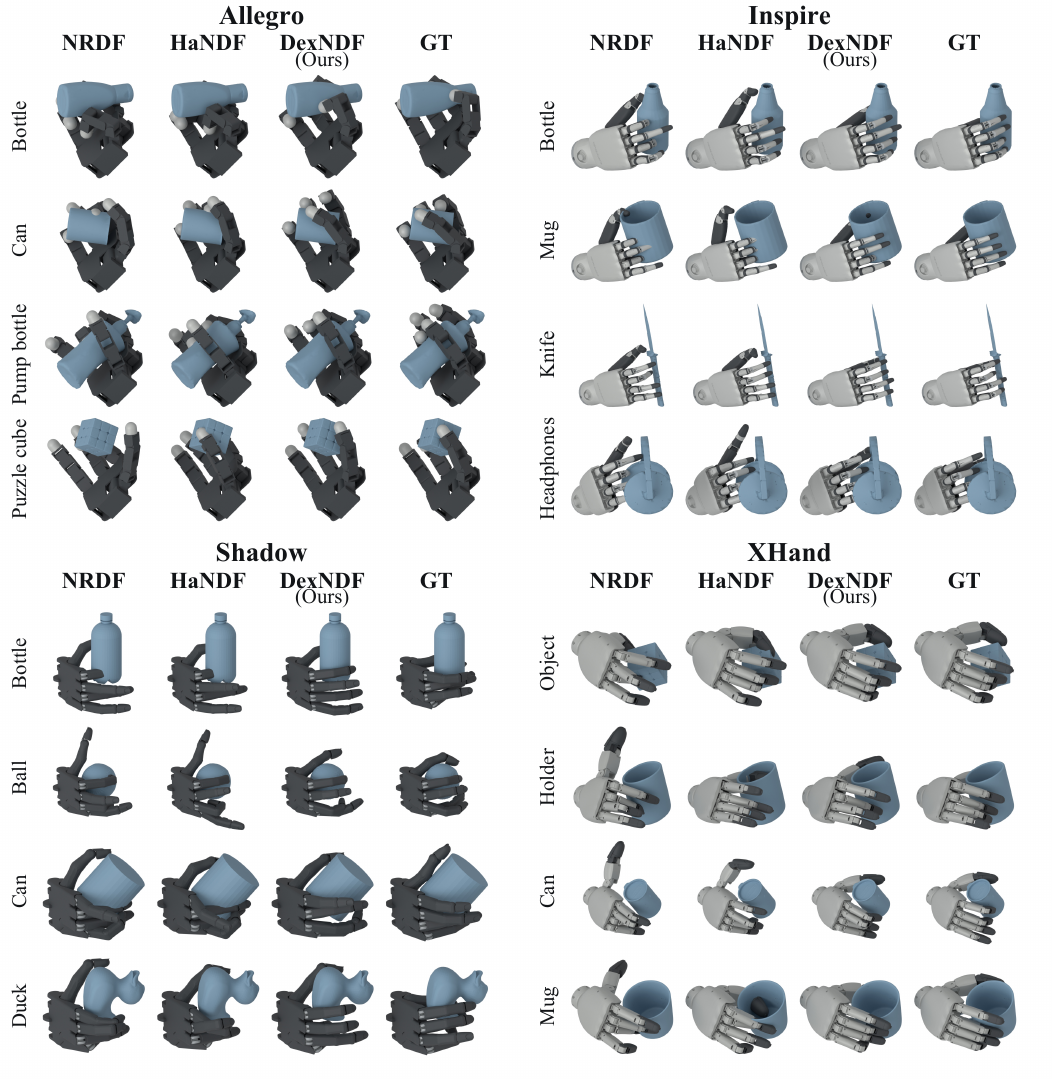}
    \caption{
        Qualitative results for dexterous hand denoising. We compare \method{} with NRDF~\cite{he2024nrdf} and HaNDF~\cite{liu2026handf} across four hand embodiments.
    }
    \label{fig:hand_denoising_supp}
\end{figure}

\begin{figure}[H]
    \centering
    \includegraphics[width=\textwidth]{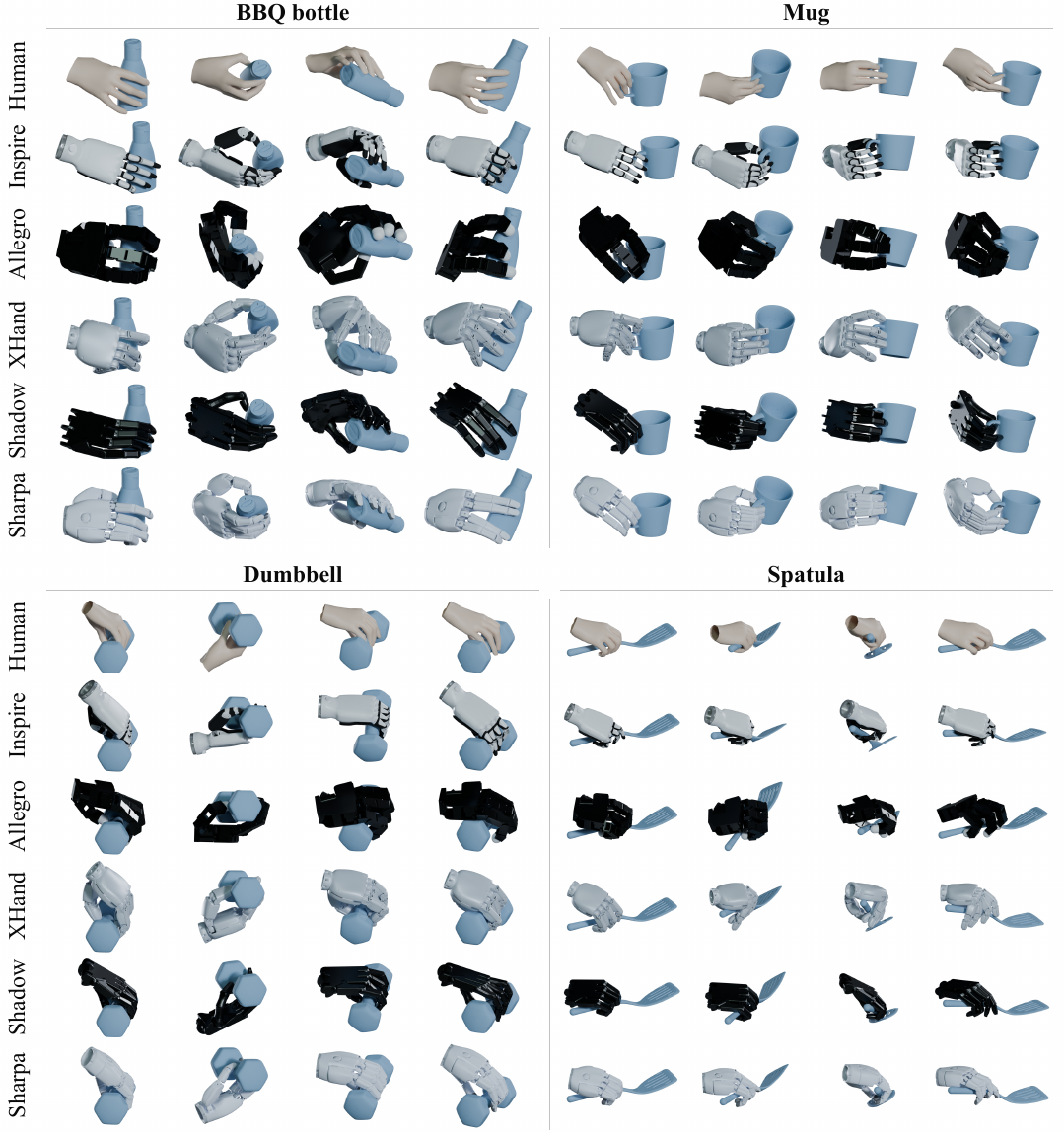}
    \caption{
        Qualitative Results for RL-based imitation learning, which transforms human demonstrations into valid robot executions.
    }
    \label{fig:rl_based_dex_mani_supp}
\end{figure}

\begin{figure}[H]
    \centering
    \includegraphics[width=\textwidth]{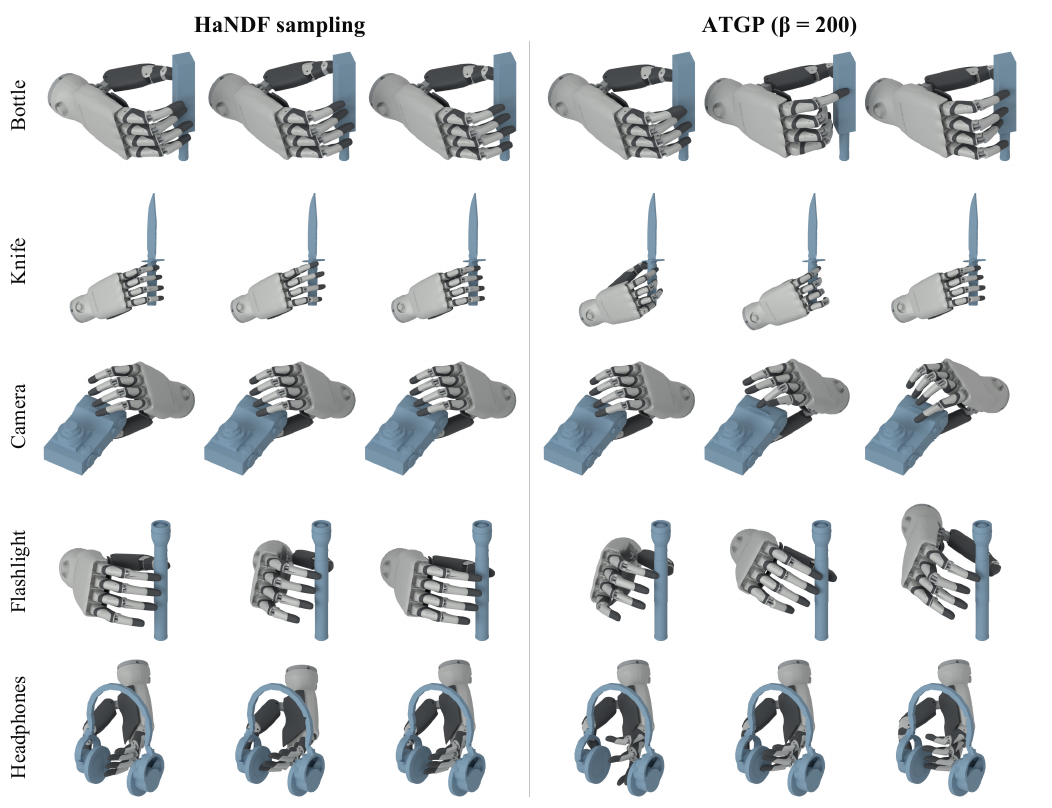}
    \caption{
        Qualitative Results for dexterous pose generation, where ATGP (right) generates more diverse solutions than the normal HaNDF-sampling (left).
    }
    \label{fig:pose_generation_supp}
\end{figure}

\begin{figure}[H]
    \centering
    \includegraphics[width=\textwidth]{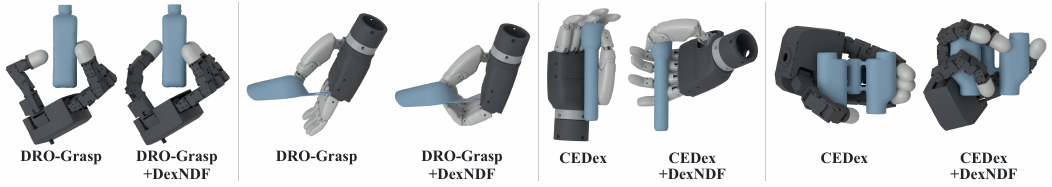}
    \caption{
        Additional qualitative results for dexterous grasping, where the hand prior also provides more plausible and stable grasps.
    }
    \label{fig:dexterous_grasping_supp}
\end{figure}

We provide additional qualitative results, including 
dexterous hand denoising in~\cref{fig:hand_denoising_supp}, RL-based imitation learning in~\cref{fig:rl_based_dex_mani_supp}, dexterous pose generation in ~\cref{fig:pose_generation_supp}, and dexterous grasping in~\cref{fig:dexterous_grasping_supp}.

\twocolumn
\section{Extended Related Work}
\label{sec:related_work_extended}

\paragraph{Dexterous imitation learning}
Learning from human demonstrations has long been an important paradigm for training robotic systems and simulated agents, spanning humanoid motion imitation \cite{peng2018deepmimic,peng2021amp,mu2026smp,yang2026omniretarget,gu2026pdfhr,shi2026egohumanoid}, dexterous hand manipulation \cite{li2025maniptrans,sharma2026one,sadjadpour2026morphometric,pan2025spider,lum2025crossing}, and animal-inspired locomotion \cite{peng2020learning}. The core idea is to leverage reference demonstrations to guide downstream learning and optimization algorithms, such as reinforcement learning \cite{sutton1998reinforcement,peng2018deepmimic} and sampling-based methods \cite{williams2016aggressive,pan2025spider}, thereby reducing unguided exploration in high-dimensional action spaces and potentially reducing reliance on expensive robot teleoperation. However, a fundamental challenge lies in preserving the fidelity and precision of demonstration-derived constraints. In particular, converting human demonstration videos into reliable training signals typically involves multiple stages, including 3D hand–object reconstruction \cite{liu2025easyhoi,chen2022alignsdf,wang2025magichoi,li20264d} and motion retargeting \cite{yang2026omniretarget,wu2026toporetarget,li2025maniptrans,pan2025spider}. Additional challenges arise from camera motion, particularly in egocentric videos \cite{zeng2026stablehand,yu2025dyn}, which further complicates accurate 3D reconstruction. Errors introduced throughout these stages can accumulate, ultimately degrading the reliability of the resulting imitation constraints.

\paragraph{Hand--object reconstruction}
Hand–object reconstruction aims to recover the 3D geometry and poses of interacting hands and objects within a unified coordinate frame. As a fundamental task in 3D computer vision, it has been widely studied for applications in AR/VR, 3D human modeling, and embodied intelligence, enabling the transformation of real-world visual observations into structured 3D representations. Building upon parametric human body models such as SMPL \cite{loper2023smpl}, MANO \cite{romero2022embodied} introduces a parametric hand model that has been widely adopted in subsequent hand reconstruction and pose estimation methods \cite{duran2024hmp,zhang2019end}. Beyond hand-only reconstruction, recent works have increasingly focused on jointly reconstructing hands and manipulated objects \cite{chen2022alignsdf,liu2025easyhoi,wang2025magichoi,li20264d,aytekin2026follow}. For instance, AlignSDF \cite{chen2022alignsdf} combines parametric pose estimation with signed distance fields (SDFs), aligning hand and object representations in 3D space to achieve detailed joint reconstruction. MagicHOI \cite{wang2025magichoi} incorporates 3D hand priors and novel-view synthesis priors to reconstruct hand–object interactions from short monocular video clips, particularly under severe occlusion. Furthermore, recent studies have explored world-frame hand–object reconstruction under moving-camera settings, such as egocentric recordings \cite{zeng2026stablehand}. Despite these advances, hand–object reconstruction remains challenging due to hand self-occlusion, mutual hand–object occlusion, geometric interpenetration, and the difficulty of reconstructing diverse objects in unconstrained environments. These challenges can introduce reconstruction errors that further propagate into downstream motion retargeting and imitation learning.

\paragraph{Motion retargeting}
Retargeting human hand motions to dexterous robotic hands plays a critical role in transferring manipulation skills across embodiments. In particular, human and robotic hands often exhibit substantial differences in morphology, geometry, joint configurations, and actuation mechanisms, posing significant challenges for motion retargeting \cite{sadjadpour2026morphometric,li2025maniptrans,sharma2026one,pan2025spider,mandi2025dexmachina,wu2026toporetarget,feng2026minimalist}. One conventional approach is to directly map human hand joints to corresponding robotic links through predefined kinematic correspondences \cite{li2025maniptrans}. However, such methods typically rely on manually specified mappings, which may not generalize well across different robotic hand morphologies. Alternatively, morphometric retargeting methods learn deformable shape parameters to adapt the MANO hand model to robotic hand geometries \cite{sadjadpour2026morphometric}. Beyond kinematic correspondence, preserving hand–object contact relationships has also been explored to improve the fidelity of manipulation retargeting \cite{sharma2026one,li2025maniptrans}. Nevertheless, retargeting errors remain difficult to eliminate due to morphological discrepancies, imperfect source demonstrations, and complex hand–object interactions. These errors can degrade the fidelity of retargeted motions and reduce the efficiency of downstream policy learning, particularly when accurate contact configurations and physically feasible interactions are required.

\paragraph{Human and hand priors}
Learned priors have been widely adopted in 3D human modeling to provide regularization during optimization \cite{duran2024hmp,tiwari2022pose,he2024nrdf,liu2026handf,ye2024g}, as well as to guide pose and motion generation \cite{he2024nrdf,liu2026handf,ye2024g}. Various generative models have been explored to represent such priors, including diffusion models \cite{ye2024g}, variational autoencoders (VAEs) \cite{duran2024hmp}, conditional variational autoencoder \cite{rempe2021humor}, neural distance fields \cite{tiwari2022pose,he2024nrdf,liu2026handf,yu2026nrmf}, and adversarial learning frameworks \cite{peng2021amp}. However, learning robust priors for dexterous robotic hands remains relatively underexplored due to several challenges. First, the scarcity of robotic hand manipulation data makes it difficult to learn accurate and generalizable priors. Second, robotic hand configurations are strongly dependent on the geometry of the interacting objects, introducing additional complexity into object-conditioned prior learning. Third, downstream applications, such as reinforcement learning and sampling-based optimization, often involve massively parallel environments and millions of rollout steps, demanding computationally efficient prior evaluation. Existing generative priors can be computationally expensive to incorporate into such pipelines, even when approximate guidance mechanisms, such as score distillation sampling (SDS) \cite{poole2023dreamfusion,ye2024g}, are employed. To address these challenges, we introduce \method{}, a Riemannian neural distance-field prior specifically designed for dexterous robotic hands. By respecting the underlying joint geometry and employing an efficient network architecture, \method{} enables scalable prior-based regularization in large-scale robotic learning and optimization.

\paragraph{Dexterous Grasping}
Dexterous grasping aims to generate grasp poses that allow a robot hand to hold an object securely under external forces. Cross-embodiment generalisation is a key challenge that many dexterous grasping methods aim to address~\cite{wu2026cedex,xu2023unidexgrasp,li2023gendexgrasp,wei2025mathcal}. Unlike manipulation approaches such as ManipTrans~\cite{li2025maniptrans}, dexterous grasping methods typically treat the grasp as a static target state to be achieved, rather than modelling dynamic interactions with the object across different poses. An optimisation process is usually incorporated to map model outputs, such as interaction maps~\cite{wei2025mathcal} or contact maps~\cite{wu2026cedex,li2023gendexgrasp}, to grasp poses for a robot hand.

\end{document}